\documentclass[10pt,twocolumn,letterpaper]{article}

\usepackage[pagenumbers]{cvpr} 

\definecolor{cvprblue}{rgb}{0.21,0.49,0.74}
\usepackage[pagebackref,breaklinks,colorlinks,allcolors=cvprblue]{hyperref}

\def\confName{CVPR}
\def\confYear{2027}

\title{CineRef: Cinematic Reference-Guided Video Generation}

\author{
Qihang Zhou$^{*}$, Chuming Lin$^{*}$, Bin-Bin Gao, Feifan Xu,
Xu Chen, Junwei Zhu, Chengjie Wang\\
{\tt\small Tencent}\\
{\tt\small Project page: \url{https://zqhang.github.io/cineref/}}
}

\usepackage{multirow}

\begin{document}

\twocolumn[{%
\begin{@twocolumnfalse}

\maketitle

\begin{center}
  \includegraphics[width=0.95\textwidth]{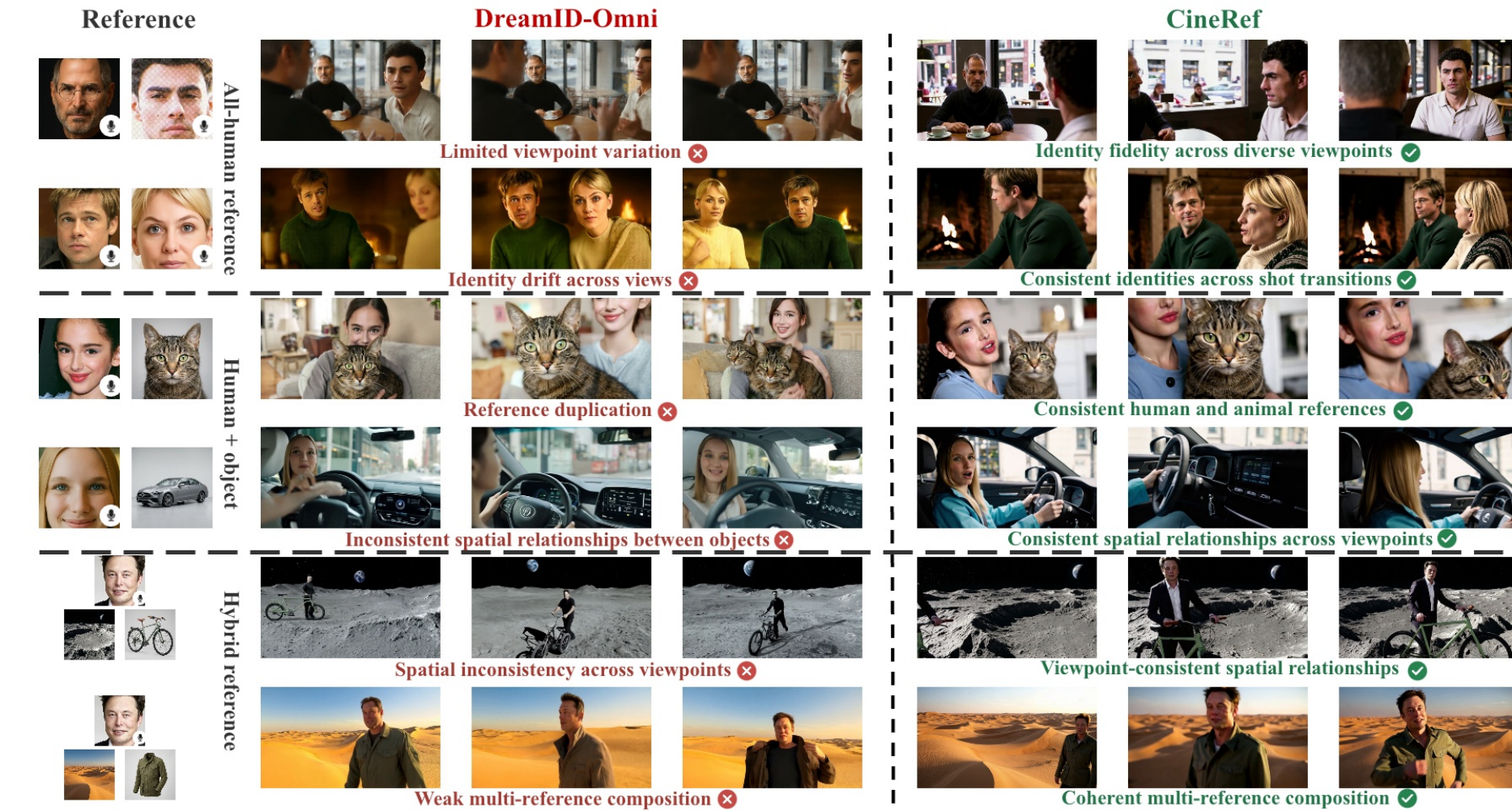}
  \captionof{figure}{Generalizable reference-following capabilities of CineRef.
Compared with DreamID-Omni, CineRef better preserves human identities, non-human references, and their spatial relationships across diverse camera motions and shot transitions. Despite being trained exclusively on human-centric reference-video pairs, CineRef demonstrates strong generalization to hybrid references, enabling coherent composition of characters, objects, and scenes.}
  \label{fig:figure1}
  \vspace{-0.2cm}
\end{center}
\end{@twocolumnfalse}}]
{\renewcommand{\thefootnote}{}\footnotetext{$^{*}$Equal contribution}}
\begin{abstract}
Cinematic reference-guided video generation synthesizes videos conditioned on reference images and audio under complex cinematic scenarios. A key challenge lies in establishing strong and persistent connections between references and generated content, particularly under large camera motions and frequent shot transitions. However, existing open-source methods primarily treat references as passive conditioning signals, making reference following unreliable. Explicitly supervising reference-to-generation correspondence for arbitrary objects remains difficult due to the lack of reliable and standardized identity measures. Our key insight is that human identity, characterized by highly discriminative facial features and supported by well-established recognition models, provides a reliable and measurable supervision signal for learning such correspondence. Building on this insight, we propose \textbf{CineRef}, a unified framework that leverages human identity supervision to establish and maintain strong reference-to-generation connections throughout the generated video. This supervision enables robust reference following for human subjects. More importantly, the learned reference-to-generation correspondence can generalize beyond human identities to non-human objects. Extensive experiments demonstrate that CineRef achieves superior identity preservation under diverse camera motions and frequent shot transitions, while also generalizing to non-human objects~\footnote{All reference faces are from OpenS2V~\citep{yuan2026opens2v} and IDBench-Omni~\citep{guo2026dreamidomni}.}.
\end{abstract}    
\newcommand{\best}[1]{\textcolor{red}{\textbf{#1}}}
\newcommand{\secondbest}[1]{\textcolor{blue}{\textbf{#1}}}
\newcommand{\up}{$\uparrow$}
\newcommand{\down}{$\downarrow$}
\newcommand{\cmark}{\checkmark}
\vspace{-0.5cm}
\section{Introduction}
\label{sec:intro}

Recent advances in video generation have enabled high-quality synthesis conditioned on diverse modalities, including text, images, and audio \citep{brooks2024sora,kong2024hunyuanvideo,teamseedance2026seedance2,minimax2026h3,hacohen2026ltx2}. Among these developments, reference-guided audio-video generation has emerged as an important direction for creating customized cinematic content from visual and audio references. A central challenge is to establish strong and persistent connections between references and generated content, particularly under large camera motions, substantial viewpoint changes, and frequent shot transitions. Existing approaches \citep{liu2025phantom,hu2025hunyuancustom,chen2025humo,jiang2025vace,guo2026dreamidomni} typically incorporate references through latent concatenation or attention-based mechanisms, leaving reference-to-generation correspondence largely implicit. Although recent methods have explored stronger reference alignment \citep{wang2026refalign}, maintaining reliable reference following under complex cinematic dynamics remains challenging, resulting in identity drift and mismatched audio-visual associations.

Explicitly establishing correspondence between references and generated content offers a promising path toward robust reference following. However, supervising such correspondence for arbitrary objects remains challenging, as reliable and standardized identity measures are not readily available across diverse object categories. Our key insight is that human identity, characterized by highly discriminative facial features and supported by well-established recognition models, provides a reliable and measurable supervision signal for learning reference-to-generation correspondence. Rather than focusing solely on human identity preservation, we leverage this supervision to learn how reference-specific information should be reflected and consistently maintained in generated content. By learning such correspondence within a general audio-video generation framework, we aim to develop reference-following capabilities that extend beyond human subjects to non-human objects.

Building on this insight, we propose \textbf{CineRef}, a unified framework that leverages human identity supervision to explicitly establish and preserve reference-to-generation correspondence throughout the generated video. However, translating identity supervision into effective video generation is nontrivial. Directly minimizing the identity distance between reference images and generated frames using a pretrained face recognition model \citep{Deng_2019_CVPR} can introduce an undesirable \textit{face-scale bias}: the model tends to enlarge generated faces to facilitate identity matching, rather than preserving the reference identity under natural facial scales. This optimization shortcut compromises facial appearance and content fidelity. To address this issue, we introduce \textbf{Dual-Anchor Reference Alignment}, which combines a reference identity anchor with a face-aware content anchor. While the identity anchor explicitly enforces reference fidelity, the content anchor provides additional flow-matching supervision over ground-truth facial regions to preserve natural facial content and spatial distribution. Together, these complementary objectives strengthen reference alignment with natural reference appearance.

Beyond establishing reference correspondence at the frame level, cinematic generation requires such correspondence to remain consistent across substantial visual variations. Large camera motions, viewpoint changes, facial-scale variations, and shot transitions can cause identity drift even when individual frames exhibit strong reference similarity. To address this challenge, we introduce \textbf{Reference Trajectory Consistency}, which constructs identity-wise trajectories from generated frames and emphasizes observations with substantial facial-scale variations. By enforcing identity consistency across these challenging observations, the proposed objective strengthens reference preservation under diverse cinematic dynamics. 
Extensive experiments on OpenS2V and our proposed CineSet demonstrate that CineRef achieves superior human identity preservation under diverse camera motions and shot transitions. More importantly, as illustrated in Figure~\ref{fig:figure1}, CineRef learns generalizable reference-following capabilities that extend beyond human identities to diverse non-human references. Our main contributions are summarized as follows:
\begin{itemize}
    \item We explore human identity supervision as a reliable and measurable proxy for learning reference-to-generation correspondence, providing a path toward reference-following capabilities that extend beyond human subjects.
    
    \item We propose \textbf{Dual-Anchor Reference Alignment}, which combines explicit identity supervision with face-aware content supervision to balance identity fidelity and natural content preservation. We further introduce \textbf{Reference Trajectory Consistency} to strengthen identity coherence across substantial visual variations.

    \item We propose \textbf{CineSet}, a benchmark featuring diverse camera motions and shot transitions. Extensive experiments demonstrate strong human identity preservation and promising generalization to non-human objects.
\end{itemize}

\begin{figure*}
    \centering
    \includegraphics[width=1\textwidth]{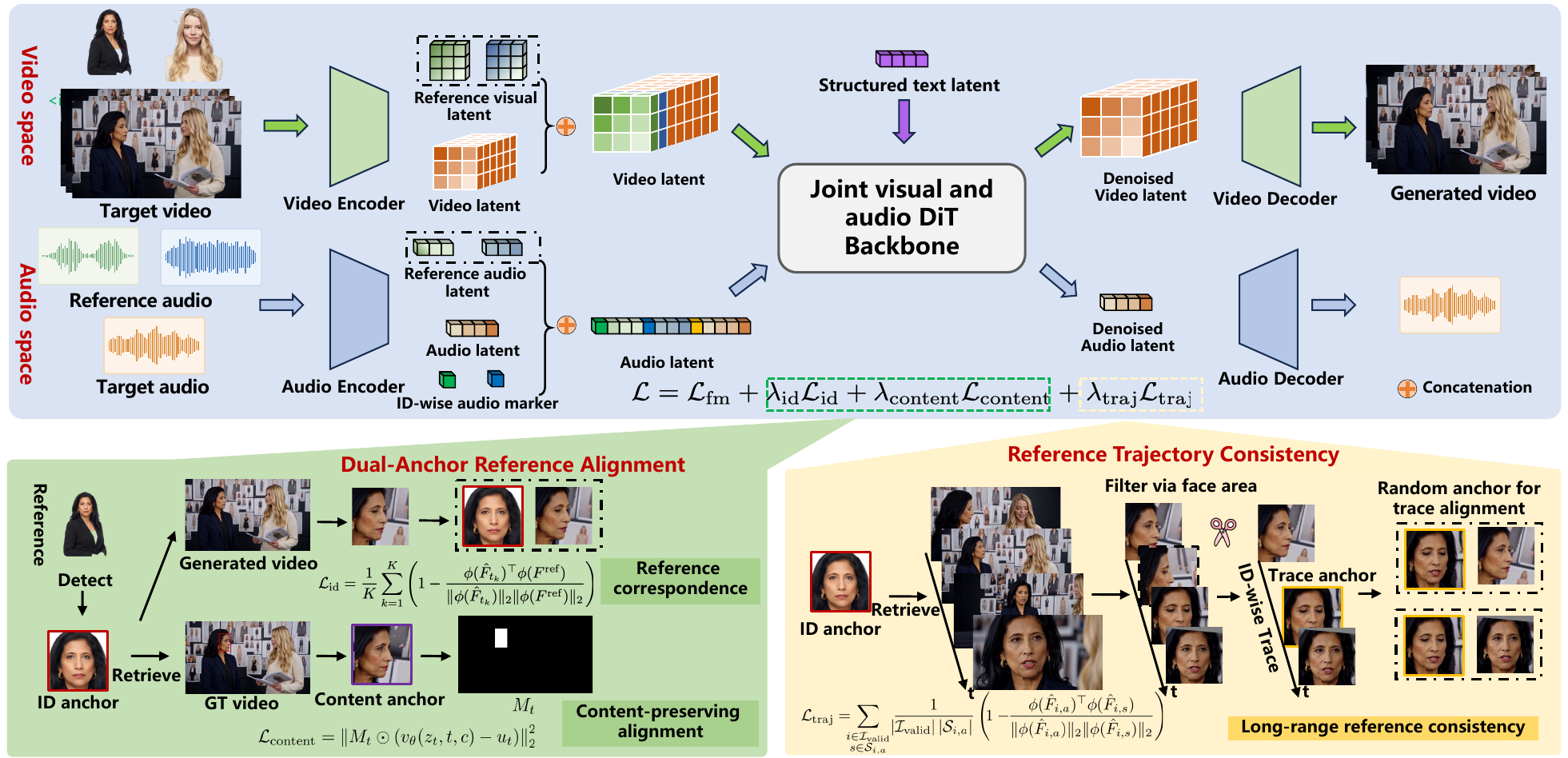}
    \vspace{-2em}
    \caption{\textbf{Overview of CineRef.}
CineRef learns generalizable reference-to-generation correspondence using exclusively human-centric training data. Dual-Anchor Reference Alignment explicitly establishes reference correspondence while preserving natural content, and Reference Trajectory Consistency maintains this correspondence across challenging cinematic variations. Audio-Visual Reference Binding further strengthens cross-modal reference associations.}
    \label{fig:placeholder}
        \vspace{-1em}
\end{figure*}
\section{Related Work}
\paragraph{Cinematic Video Generation.}
Recent generative models have advanced from silent video synthesis toward unified audio-visual generation. Proprietary systems such as Seedance \citep{teamseedance2026seedance2,bytedance2026seedance25} and Kling \citep{klingteam2025klingomnitechnicalreport} demonstrate impressive cinematic capabilities, including synchronized audio, complex camera motions, and multi-shot storytelling, while their closed-source nature limits systematic investigation. Meanwhile, open-source models have made substantial progress. JavisDiT++ \citep{liu2026javisditpp} improves cross-modal synchronization through modality-specific modeling and temporally aligned positional encoding. LTX-2 \citep{hacohen2026ltx2} adopts asymmetric audio-video streams with bidirectional interaction, while SkyReels-V4 \citep{chen2026skyreelsv4} extends joint generation to multimodal conditioning. MAVIN \citep{liu2026mavin} and UnityShots \citep{huang2026unityshots} further explore multi-shot generation through identity-aware propagation and cross-shot memory. DreamID-Omni \citep{guo2026dreamidomni} addresses identity-timbre mismatch and speaker confusion in human-centric audio-video generation. However, reliably preserving reference-specific information under camera motions and shot transitions remains challenging.
\vspace{-1em}
\paragraph{Reference-Guided Video Generation.}
Reference-guided video generation aims to preserve reference-specific information while accommodating novel textual, spatial, motion, and audio conditions. Phantom \citep{liu2025phantom} supports single- and multi-subject generation through cross-modal alignment, while VACE \citep{jiang2025vace} integrates reference-to-video generation into a unified creation and editing framework. HuMo \citep{chen2025humo} jointly models text, reference images, and audio for human-centric generation, and MAGREF \citep{deng2025magref} extends reference control to arbitrary and multiple subjects through region-aware guidance and feature injection. However, strengthening reference fidelity can also introduce content entanglement and copy-and-paste artifacts. Phantom-Data \citep{chen2025phantomdata} investigates this issue, while Saber \citep{zhou2025saber} employs masked training and augmentation to alleviate such artifacts. Related work in face-centric synthesis, such as SimSwap \citep{chen2020simswap}, combines identity preservation with target-attribute retention. More recently, RefAlign \citep{wang2026refalign} improves subject consistency by aligning reference representations with a visual foundation model. For audio-conditioned human generation, HunyuanVideo-Avatar \citep{chen2025hunyuanvideoavatar} introduces face-aware audio conditioning, while InterActHuman \citep{wang2025interacthuman} establishes region-specific audio-visual associations. Building on these developments, CineRef leverages measurable human identity supervision to explicitly strengthen reference-to-generation correspondence, while preserving natural content and maintaining identity consistency across challenging cinematic variations. Furthermore, we explore the generalization of the learned reference-following capability beyond human identities to non-human objects.
\section{CineRef}
\subsection{Problem Formulation}
Given visual reference latents $\{\mathbf{z}^{\mathrm{ref}}_i\}_{i=1}^{N}$ and audio reference latents $\{\mathbf{a}^{\mathrm{ref}}_j\}_{j=1}^{M}$, cinematic reference-guided video generation aims to synthesize video and audio content conditioned on these references and textual information. We build CineRef upon a joint audio-video flow-matching framework. Let $\mathbf{z}_t=(1-t)\mathbf{z}_0+t\mathbf{z}_1$ and $\mathbf{a}_t=(1-t)\mathbf{a}_0+t\mathbf{a}_1$ denote the interpolated video and audio latents at timestep $t\in[0,1]$, where $\mathbf{z}_1$ and $\mathbf{a}_1$ are Gaussian noise endpoints. The model jointly predicts the video and audio velocity fields:
\begin{equation}
\begin{aligned}
\{\hat{\mathbf{v}}_t^z,\hat{\mathbf{v}}_t^a\}
=
\operatorname{CineRef}_{\theta}\big(
\mathbf{z}_t,\mathbf{a}_t,
\{\mathbf{z}^{\mathrm{ref}}_i\}_{i=1}^{N},\{\mathbf{a}^{\mathrm{ref}}_j\}_{j=1}^{M},
\mathbf{c},t
\big), \nonumber
\end{aligned}
\label{eq:formulation}
\end{equation}
where $\mathbf{c}$ denotes the textual conditioning information. The standard flow-matching objective is
\begin{equation}
\mathcal{L}_{\mathrm{fm}}
=
\mathbb{E}_{\mathbf{z}_0,\mathbf{a}_0,\mathbf{z}_1,\mathbf{a}_1,t}
\big[
\|\hat{\mathbf{v}}_t^z-\mathbf{u}_t^z\|_2^2
+
\|\hat{\mathbf{v}}_t^a-\mathbf{u}_t^a\|_2^2
\big],
\label{eq:flow_matching}
\end{equation}
where $\mathbf{u}_t^z=\mathbf{z}_1-\mathbf{z}_0$ and $\mathbf{u}_t^a=\mathbf{a}_1-\mathbf{a}_0$ are the corresponding target velocity fields.

\subsection{Approach Overview}

CineRef aims to establish strong and persistent correspondence between references and generated content under challenging cinematic conditions, including large camera motions and frequent shot transitions. Explicitly supervising such correspondence for arbitrary objects is difficult due to the lack of reliable identity measures. We therefore leverage human identity as a measurable supervision proxy to learn reference-to-generation correspondence within a general audio-video generation framework.

As illustrated in Fig.~2, CineRef introduces two complementary objectives for establishing and preserving reference correspondence. First, \textbf{Dual-Anchor Reference Alignment} explicitly aligns generated human identities with their visual references while preserving natural facial content and scale. Second, \textbf{Reference Trajectory Consistency} strengthens identity coherence across generated observations exhibiting substantial visual variations, helping maintain reference correspondence throughout the video. For multimodal generation, we additionally employ \textbf{Audio-Visual Reference Binding} to associate visual references with their corresponding audio and textual conditions.

\begin{table*}[t]
\centering
\caption{Subject-driven video generation comparison on the OpenS2V benchmark. Note that MotionAmplitude relies on Farnebäck optical flow, which cannot reliably distinguish subject motion from camera-induced displacement, while MotionSmoothness relies on QAlignVideoScore, a general-purpose video quality assessor. Neither metric fully captures the richness of cinematic dynamics, particularly under complex camera motions and shot transitions.}
\vspace{-0.5em}
\label{tab:opens2v}
\setlength{\tabcolsep}{2pt}
\resizebox{\textwidth}{!}{
\begin{tabular}{lcccccccc}
\toprule
\textbf{Method}
& \textbf{TotalScore\up}
& \textbf{Aesthetics\up}
& \textbf{MotionSmoothness\up}
& \textbf{MotionAmplitude\up}
& \textbf{FaceSim-Cur\up}
& \textbf{GmeScore\up}
& \textbf{NexusScore\up}
& \textbf{NaturalScore\up} \\
\midrule

\multicolumn{9}{c}{\textbf{\textit{Closed-source}}} \\
\midrule

Vidu2.0
& 51.95\%
& 41.48\%
& 90.45\%
& 13.52\%
& 35.11\%
& 67.57\%
& 43.37\%
& 65.88\% \\

Pika2.1
& 51.88\%
& 46.88\%
& 87.06\%
& 24.71\%
& 30.38\%
& 69.19\%
& 45.40\%
& 63.32\% \\

Kling1.6
& 56.23\%
& 44.59\%
& 86.93\%
& \best{41.60\%}
& 40.10\%
& 66.20\%
& 45.89\%
& \secondbest{74.59\%} \\

\midrule
\multicolumn{9}{c}{\textbf{\textit{Open-source}}} \\
\midrule

Saber-14B
& 57.91\%
& 42.42\%
& 96.12\%
& 21.12\%
& 49.89\%
& 67.50\%
& \secondbest{47.22\%}
& 72.55\% \\

VACE-14B
& 57.55\%
& \secondbest{47.21\%}
& 94.97\%
& 15.02\%
& 55.09\%
& 67.27\%
& 44.08\%
& 67.04\% \\

SkyReels-A2-P14B
& 52.25\%
& 39.41\%
& 87.93\%
& 25.60\%
& 45.95\%
& 64.54\%
& 43.75\%
& 60.32\% \\

Phantom-14B
& 56.77\%
& 46.39\%
& 96.31\%
& \secondbest{33.42\%}
& 51.46\%
& \best{70.65\%}
& 37.43\%
& 69.35\% \\

MAGREF-480P
& 52.51\%
& 45.02\%
& 93.17\%
& 21.81\%
& 30.83\%
& \secondbest{70.47\%}
& 43.04\%
& 66.90\% \\

VINO
& 57.85\%
& 45.92\%
& 94.73\%
& 12.30\%
& 52.00\%
& 69.69\%
& 42.67\%
& 71.99\% \\

Kaleido
& 56.59\%
& 46.15\%
& \best{98.11\%}
& 12.67\%
& 34.56\%
& 67.51\%
& 41.70\%
& \best{82.18\%} \\

BindWeave
& 57.61\%
& 45.55\%
& 95.90\%
& 13.91\%
& 53.71\%
& 67.79\%
& 46.84\%
& 66.85\% \\

RefAlign-14B
& \secondbest{60.42\%}
& 46.84\%
& \secondbest{97.61\%}
& 22.48\%
& \secondbest{55.23\%}
& 68.32\%
& \best{48.52\%}
& 73.63\% \\

LTX-Ingredients
& 43.33\%
& 30.67\%
& 93.96\%
& 20.74\%
& 19.76\%
& 59.06\%
& 36.60\%
& 58.39\% \\

\midrule

\textbf{CineRef}
& \best{61.40\%}
& \best{48.34\%}
& 90.83\%
& 14.77\%
& \best{74.13\%}
& 65.04\%
& 44.53\%
& 68.32\% \\

\bottomrule
\end{tabular}
}
\vspace{-0.5cm}
\end{table*}
\subsection{Dual-Anchor Reference Alignment}
To explicitly supervise reference-to-generation correspondence, we leverage pretrained face recognition models to measure identity similarity between visual references and generated frames. However, directly optimizing identity similarity can compromise the naturalness of generated content. Given a reference image $I^{\mathrm{ref}}$ and a generated video $\hat{V}$, we uniformly sample $K$ frames along the temporal axis and perform face detection and alignment using RetinaFace. We then extract identity embeddings from the sampled generated faces and the reference face using a pretrained ArcFace encoder $\phi(\cdot)$. The reference identity supervision is formulated as
\vspace{-0.5em}
\begin{equation}
\mathcal{L}_{\mathrm{id}}
=
\frac{1}{K}
\sum_{k=1}^{K}
\left(
1-
\frac{
\phi(\hat{F}_{s_k})^{\top}\phi(F^{\mathrm{ref}})
}{
\|\phi(\hat{F}_{s_k})\|_2
\|\phi(F^{\mathrm{ref}})\|_2
}
\right),
\label{eq:id_loss}
\vspace{-0.5em}
\end{equation}
where $\{s_k\}_{k=1}^{K}$ denotes the sampled frame indices, $F^{\mathrm{ref}}$ is the aligned face crop from the reference image, and $\hat{F}_{s_k}$ is the aligned face crop from the generated frame at $s_k$.

However, we observe that directly optimizing $\mathcal{L}_{\mathrm{id}}$ introduces an undesirable \textit{face-scale bias}, as illustrated in Fig.~3. Since the identity loss is computed on detected and aligned face crops, it does not directly constrain the spatial extent of faces in the generated frames. Consequently, the model may enlarge generated faces to facilitate identity matching, rather than preserving the reference identity under natural variations in facial scale. This optimization shortcut can lead to oversized faces, reduced expression diversity, and degraded content fidelity.
\begin{figure}[t]
    \centering 
\includegraphics[width=1\linewidth]{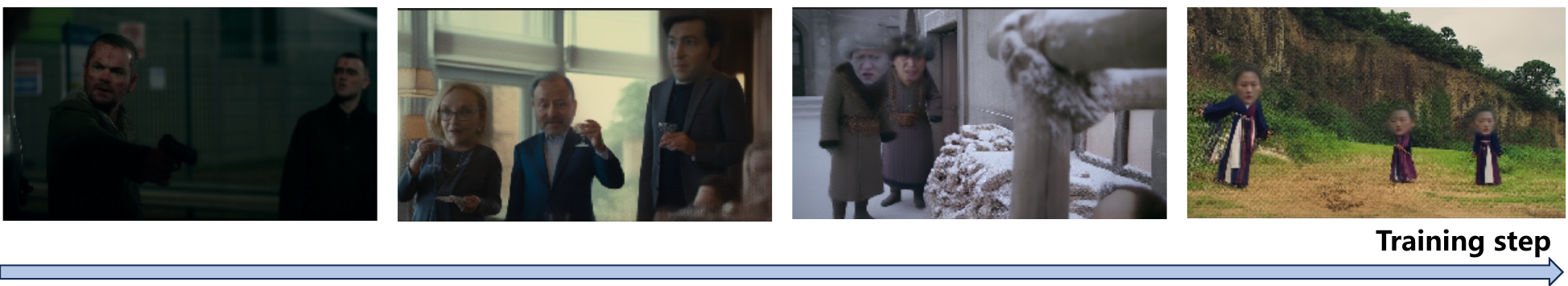}
    \vspace{-2em}
    \caption{Face-scale bias with only the ID anchor.}
    \vspace{-1em}
    \label{fig:figure-face.pdf}
\end{figure}
We introduce \textbf{Dual-Anchor Reference Alignment}, which combines two complementary anchors: a reference identity anchor and a content anchor. The identity anchor determines \textit{who} to generate by enforcing similarity to the reference identity, while the content anchor constrains \textit{how} the identity should naturally appear in the generated video.

Specifically, we construct the content anchor from ground-truth facial regions and introduce additional face-aware supervision into the flow-matching objective. For each ground-truth frame $I_s$, we detect the corresponding facial region and construct a face-aware mask $M_s$. The frame-wise masks are combined into a video-level mask $M$, which defines the content supervision:
\vspace{-0.5em}
\begin{equation}
\mathcal{L}_{\mathrm{content}}
=
\left\|
M\odot
\left(
\hat{\mathbf{v}}_t^z
-
\mathbf{u}_{t}
\right)
\right\|_2^2,
\label{eq:content_loss}
\end{equation}
where $\hat{\mathbf{v}}_t^z$ denotes the predicted video velocity field in Eq.~\eqref{eq:flow_matching} and $\mathbf{u}_{t}$ is the corresponding flow-matching target. The pixel-space frame-wise masks $M_s$ are downsampled to the VAE latent grid before being combined into the video-level mask $M$.

Since $M$ is derived from ground-truth facial regions, $\mathcal{L}_{\mathrm{content}}$ places additional supervision on facial content within its natural spatial extent, counteracting the face-enlargement shortcut induced by the identity objective. The two anchors provide complementary supervision: the reference identity anchor encourages strong identity fidelity, while the content anchor reinforces natural facial appearance and spatial distribution. Together, they strengthen reference-to-generation alignment while preserving natural facial scale, pose, expression, and overall content fidelity.
\subsection{Reference Trajectory Consistency}
While Dual-Anchor Reference Alignment establishes correspondence between reference identities and generated frames, maintaining identity consistency across substantial cinematic variations remains challenging. Large camera motions, viewpoint changes, facial-scale variations, and shot transitions can introduce identity drift, which frame-wise reference supervision does not directly address. We therefore introduce \textbf{Reference Trajectory Consistency} to encourage identity coherence across challenging observations within the generated video.

For each identity $i$, we detect and track its occurrences in the generated video and construct an identity-wise trajectory $\mathcal{T}_i=\{\hat{F}_{i,s}\}_{s\in\mathcal{V}_i}$, where $\mathcal{V}_i$ denotes the set of valid frame indices and $\hat{F}_{i,s}$ is corresponding aligned face crop. We randomly select a generated observation at frame $a$ as the trajectory anchor (``Trace anchor'' in Fig.~2), rather than using the input reference as in Dual-Anchor Reference Alignment. To focus on challenging observations, we measure the relative facial-area variation $\Delta A_{i,s}=|A_{i,s}-A_{i,a}|/A_{i,a}$, where $A_{i,s}$ denotes the detected face area. We then construct a candidate set $\mathcal{C}_{i,a}=\{s\in\mathcal{V}_i:\Delta A_{i,s}>\tau_A\}$, where $\tau_A$ is a predefined threshold. We randomly sample up to $K_{\mathrm{traj}}$ observations, retaining all candidates when fewer are available. The sampled set $\mathcal{S}_{i,a}\subseteq\mathcal{C}_{i,a}$ satisfies $|\mathcal{S}_{i,a}|=\min(K_{\mathrm{traj}},|\mathcal{C}_{i,a}|)$. The trajectory consistency loss is defined as
\vspace{-0.5em}
\begin{equation}
\mathcal{L}_{\mathrm{traj}}
= \hspace{-0.2cm}
\sum_{\substack{i\in\mathcal{I}_{\mathrm{valid}}\\s\in\mathcal{S}_{i,a}}}
\frac{1}{\hspace{-0.1cm}|\mathcal{I}_{\mathrm{valid}}|\,|\mathcal{S}_{i,a}|}
\left(
\hspace{-0.1cm}1-\hspace{-0.1cm}
\frac{
\phi(\hat{F}_{i,a})^\top\phi(\hat{F}_{i,s})
}{
\|\phi(\hat{F}_{i,a})\|_2\|\phi(\hat{F}_{i,s})\|_2
}
\right), \nonumber
\label{eq:traj_loss}
\vspace{-0.5em}
\end{equation}
where $\mathcal{I}_{\mathrm{valid}}$ contains identities with at least one sampled observation, and $\phi(\cdot)$ denotes the pretrained ArcFace encoder. By aligning identity representations across observations with substantial facial-scale variations, this objective promotes identity consistency across cinematic shots without explicitly constraining facial expressions. Finally, the overall training objective combines flow matching
with the proposed reference supervision terms:
\vspace{-0.5em}
\begin{equation}
\mathcal{L}
=
\mathcal{L}_{\mathrm{fm}}
+
\lambda_{\mathrm{id}}\mathcal{L}_{\mathrm{id}}
+
\lambda_{\mathrm{content}}\mathcal{L}_{\mathrm{content}}
+
\lambda_{\mathrm{traj}}\mathcal{L}_{\mathrm{traj}},
\label{eq:overall_loss}
\vspace{-0.5em}
\end{equation}
where $\lambda_{\mathrm{id}}$, $\lambda_{\mathrm{content}}$,
and $\lambda_{\mathrm{traj}}$ are the weighting coefficients.

\subsection{Audio-Visual Reference Binding}
Considering the need for coherent audio and visual content in joint audio-video generation, we introduce \textbf{Audio-Visual Reference Binding} to establish explicit correspondence between visual identities and their associated audio references. We organize the $M$ audio references above into $N$ aligned slots ($i=1,\ldots,N$), zero-padding missing audio inputs while retaining their learnable markers. Specifically, each audio reference is prepended with an identity-specific learnable marker $\mathbf{m}_i$, forming $\tilde{\mathbf{a}}^{\mathrm{ref}}_i=[\mathbf{m}_i,\mathbf{a}^{\mathrm{ref}}_i]$. We align the temporal RoPE coordinate of each audio marker with that of its corresponding visual reference to encourage consistent cross-modal associations. The resulting slot-wise realization of Eq.~\eqref{eq:formulation} is formulated as
\vspace{-0.5em}
\begin{equation}
\begin{aligned}
\{\hat{\mathbf{v}}_t^z,\hat{\mathbf{v}}_t^a\}
=
\operatorname{CineRef}_{\theta}\big(
&[\mathbf{z}^{\mathrm{ref}}_1,\ldots,\mathbf{z}^{\mathrm{ref}}_N,\mathbf{z}_t],\\
&\hspace{-2cm}[\tilde{\mathbf{a}}^{\mathrm{ref}}_1,\ldots,
\tilde{\mathbf{a}}^{\mathrm{ref}}_N,\mathbf{a}_t],
\mathbf{c},t
\big).
\end{aligned}
\label{eq:av_binding}
\vspace{-1em}
\end{equation}

\begin{table*}[t]
\centering
\caption{Audio-visual generation comparison on CineSet under single-shot and multi-shot settings.}
\vspace{-0.5em}
\setlength{\tabcolsep}{3pt}
\footnotesize
\begin{tabular}{l|l|l|ccccccc}
\toprule
\textbf{Setting}
& \textbf{Dataset}
& \textbf{Method}
& \textbf{SpkSim \up}
& \textbf{Sync-C \up}
& \textbf{LSE-D \down}
& \textbf{FaceSim-Cur \up}
& \textbf{FaceSim-Arc \up}
& \textbf{GmeScore \up}
& \textbf{Aesthetics \up} \\
\midrule

\multirow{8}{*}{\textbf{Single-shot}}
& \multirow{4}{*}{CineSet-single}
& MiniMax-H3
& \best{0.7011}
& \best{5.3967}
& \secondbest{7.4870}
& \secondbest{0.7218}
& \secondbest{0.6865}
& \secondbest{0.5203}
& \best{5.5941} \\

&
& DreamID-Omni
& 0.2356
& 0.8760
& 10.9440
& 0.5122
& 0.4851
& 0.5130
& 5.4820 \\

&
& LTX-Ingredients
& 0.2194
& 3.6030
& 7.6450
& 0.2717
& 0.2535
& \best{0.5366}
& 4.6650 \\

&
& CineRef
& \secondbest{0.5345}
& \secondbest{4.4484}
& \best{7.4619}
& \best{0.8359}
& \best{0.8112}
& 0.4918
& \secondbest{5.5099} \\

\cmidrule(lr){2-10}

& \multirow{4}{*}{CineSet-multi}
& MiniMax-H3
& \best{0.5981}
& \secondbest{3.2430}
& 10.0655
& \secondbest{0.6933}
& \secondbest{0.6564}
& \secondbest{0.4998}
& \best{5.7218} \\

&
& DreamID-Omni
& 0.2712
& 0.8870
& 11.5970
& 0.4246
& 0.4052
& 0.4807
& 5.5080 \\

&
& LTX-Ingredients
& 0.2571
& \best{3.3450}
& \secondbest{8.3110}
& 0.1662
& 0.1558
& \best{0.5119}
& 4.6620 \\

&
& CineRef
& \secondbest{0.4466}
& 3.0417
& \best{8.0814}
& \best{0.7301}
& \best{0.7067}
& 0.4844
& \secondbest{5.5272} \\

\midrule

\multirow{8}{*}{\textbf{Multi-shot}}
& \multirow{4}{*}{CineSet-single}
& MiniMax-H3
& \best{0.6988}
& \best{4.7109}
& \secondbest{7.2815}
& \secondbest{0.7362}
& \secondbest{0.6985}
& 0.5125
& \best{5.6779} \\

&
& DreamID-Omni
& 0.3611
& 3.5070
& 9.1910
& 0.6629
& 0.6400
& \best{0.5278}
& \secondbest{5.5430} \\

&
& LTX-Ingredients
& 0.1827
& 2.9890
& 8.0170
& 0.2449
& 0.2351
& \secondbest{0.5140}
& 4.6910 \\

&
& CineRef
& \secondbest{0.5134}
& \secondbest{3.9013}
& \best{7.2194}
& \best{0.7978}
& \best{0.7707}
& 0.4794
& 5.4378 \\

\cmidrule(lr){2-10}

& \multirow{4}{*}{CineSet-multi}
& MiniMax-H3
& \best{0.6006}
& 3.3291
& 9.3634
& \secondbest{0.7096}
& \secondbest{0.6728}
& \best{0.5085}
& \best{5.6924} \\

&
& DreamID-Omni
& 0.3265
& 2.1110
& 9.9710
& 0.5104
& 0.4880
& \secondbest{0.4948}
& \secondbest{5.5040} \\

&
& LTX-Ingredients
& 0.2272
& \secondbest{3.3540}
& \secondbest{7.9720}
& 0.1669
& 0.1516
& 0.4781
& 4.5750 \\

&
& CineRef
& \secondbest{0.4106}
& \best{3.8334}
& \best{7.4437}
& \best{0.7225}
& \best{0.6943}
& 0.4818
& 5.4845 \\

\bottomrule
\end{tabular}
\vspace{-1em}
\label{tab:cineset_comparison}
\end{table*}

\begin{figure*}
    \centering    \includegraphics[width=1\linewidth]{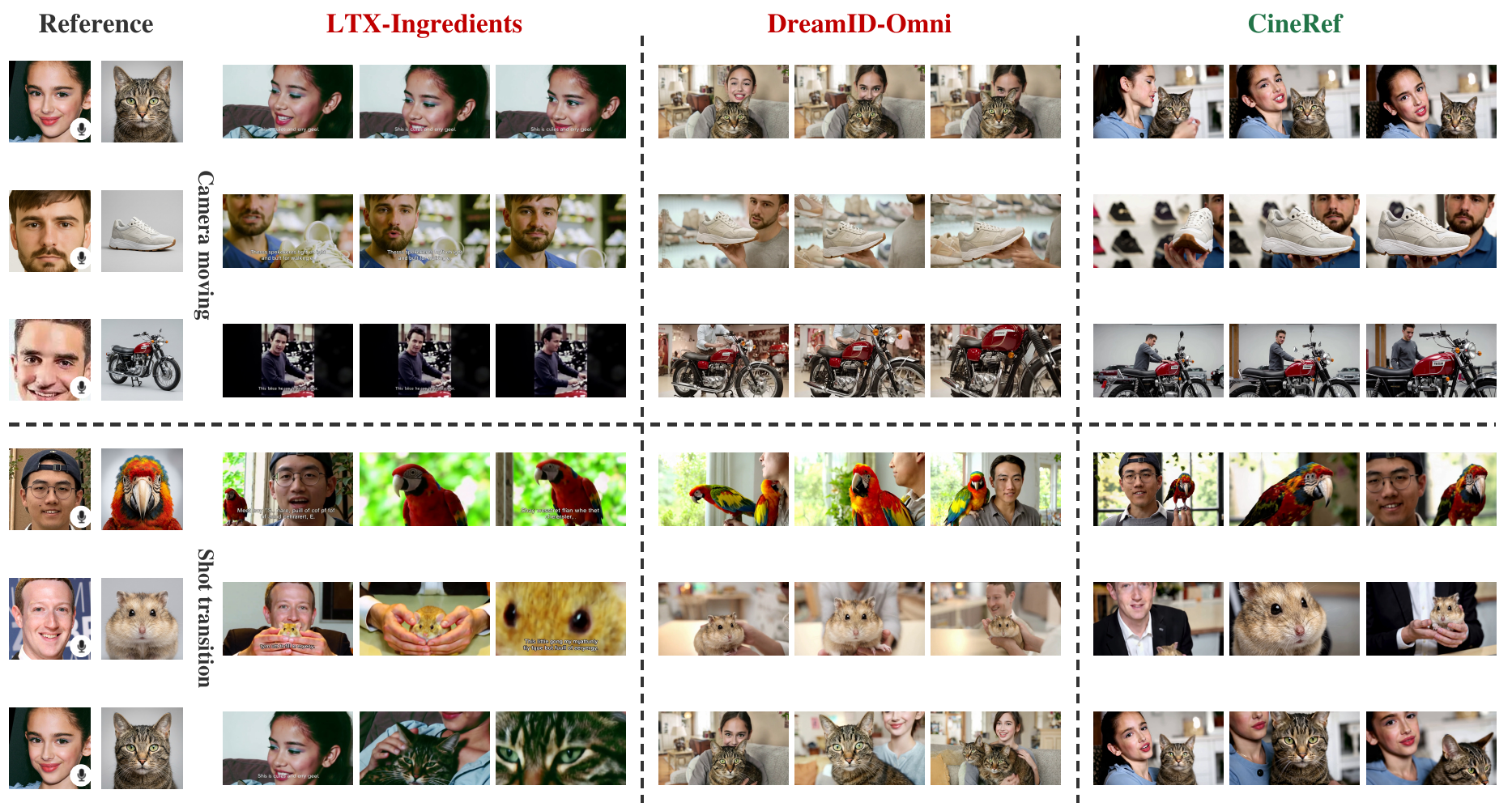}
    \vspace{-2em}
    \caption{Qualitative comparison on non-human references. Trained without non-human reference data, CineRef generalizes to non-human subjects and follows the reference faithfully, while LTX-Ingredients and DreamID-Omni, despite using such data for training, show inferior reference following.}
    \vspace{-1em}
    \label{fig:figure4}
\end{figure*}

\section{Experiments}
\subsection{Experiment Setup}
\paragraph{Datasets and Evaluation Metrics.}
Our training data consists exclusively of human-centric
video clips, with no non-human reference-video pairs included during training. Details of the training data
construction pipeline are provided in
Appendix~\ref{sec: Dataset Construction}.
We evaluate CineRef on two complementary benchmarks:
OpenS2V \citep{yuan2026opens2v} and our proposed CineSet.
OpenS2V provides a comprehensive evaluation of
reference-guided video generation, while CineSet focuses
on reference following under challenging cinematic
conditions, including large camera motions, frequent
shot transitions, and multi-subject interactions. CineSet-single and CineSet-multi denote its single-subject (60 samples) and two-subject (40 samples) subsets, respectively. CineSet contains 140 reference images and 140 reference
audio clips in total. The reference images are sourced
from the publicly available OpenS2V and IDBench-Omni
datasets \citep{yuan2026opens2v,guo2026dreamidomni}.
For each sample, we construct both single-shot and
multi-shot variants. The single-shot variant consists
of a continuous 10-second sequence, while the multi-shot
variant contains three 5-second shots separated by hard
cuts. Both variants feature diverse camera motions to
evaluate reference preservation under substantial visual
changes. All videos are generated at a resolution of
$1344\times768$ and 24 FPS. Further details are provided
in Appendix~\ref{Sec: CineSet Benchmark Construction}.

For OpenS2V, we follow the benchmark's evaluation
protocol. As for CineSet, we evaluate reference-guided
audio-video generation from multiple complementary
aspects. We report FaceSim-Cur and FaceSim-Arc to
measure facial identity preservation. On the
non-human-subject subset (Table~\ref{tab:object_comparison}),
we additionally report ObjSim to assess fine-grained
object appearance preservation via bidirectional
DINOv2 patch matching.
SpkSim measures speaker identity preservation in the
audio modality. We further use Sync-C and LSE-D to
assess audio-visual synchronization, where higher
Sync-C and lower LSE-D indicate better synchronization.
Finally, GmeScore and Aesthetics evaluate semantic
consistency and visual aesthetics, respectively.
Detailed metric definitions are provided in
Appendix~\ref{sec:Baseline and Evaluation Metrics}.
\vspace{-1em}

\paragraph{Implementation Details.}
We build CineRef upon the publicly available LTX-2.3 backbone~\citep{ltx2026ltx23}, which does not natively support explicit correspondence between multiple visual references and their associated audio references. To enable reference-guided audio-video generation, we adapt the backbone and fine-tune both its video and audio branches using LoRA. The LoRA rank and scaling factor are both set to 384. We employ AdamW with a learning rate of $1\times10^{-4}$ and adopt multi-resolution training at 360p, 480p, 540p, 720p, and 960p, with videos sampled at 24 FPS. Each reference audio is cropped or padded to 5 seconds, while reference images are randomly resized during training to improve robustness to different reference scales. For each video clip, we randomly sample four target frames for identity supervision. Each target latent is decoded together with its preceding two latent frames to obtain a 17-frame segment, from which the final frame is used for supervision. We use RetinaFace for face detection and alignment, with a confidence threshold of 0.5 to filter unreliable detections. The aligned face crops are resized to $256\times256$ and encoded using ArcFace. Reference-target pairs with ArcFace cosine similarity below 0.5 are excluded. We set $\lambda_{\mathrm{id}}=0.5$, $\lambda_{\mathrm{content}}=0.3$, and $\lambda_{\mathrm{traj}}=0.3$. For Reference Trajectory Consistency, we sample up to $K_{\mathrm{traj}}=3$ observations per trajectory and maintain trajectories for at most three valid identities. Candidate observations are selected when their facial-area variation relative to the trajectory anchor exceeds 20\%. If fewer than $K_{\mathrm{traj}}$ candidates are available, all available candidates are retained. During inference, we transfer the trained LoRA weights to the corresponding distilled LTX-2.3 model with a LoRA strength of 1.0. We generate videos at 768p resolution using 8 denoising steps.
\vspace{-0.5em}

\subsection{Main Results}
\paragraph{Reference-Guided Video Generation.}
We first evaluate CineRef on the OpenS2V benchmark to assess its ability to preserve human identity while generating videos under diverse conditions. We compare against representative closed-source methods, including Vidu2.0 \citep{bao2024vidu}, Pika2.1 \citep{pika2024pikascenes}, Kling1.6 \citep{klingteam2025klingomnitechnicalreport}. Open-source baselines include Saber-14B \citep{zhou2025saber}, VACE-14B \citep{jiang2025vace}, SkyReels-A2-P14B \citep{fei2025skyreels}, Phantom-14B \citep{liu2025phantom}, MAGREF-480P \citep{deng2025magref}, VINO \citep{chen2026vino}, Kaleido \citep{zhang2025kaleido}, BindWeave \citep{li2026bindweave}, and RefAlign-14B \citep{wang2026refalign}. We additionally include LTX-Ingredients, the reference-conditioning (``ingredients'') pipeline of LTX-2.3~\citep{ltx2026ltx23}, which shares the underlying backbone with CineRef. As shown in Table~1, CineRef achieves the highest FaceSim-Cur of 74.13\%, substantially outperforming the second-best result of 55.23\%. This improvement demonstrates that explicit human identity supervision establishes stronger correspondence between reference identities and generated content. CineRef also achieves the highest TotalScore of 61.40\% and Aesthetics score of 48.34\%, indicating strong overall performance alongside improved identity preservation. With the same underlying backbone as LTX-Ingredients, CineRef improves FaceSim-Cur from 19.76\% to 74.13\% and TotalScore from 43.33\% to 61.40\%. 

\begin{table}[t]
\centering
\caption{Quantitative comparison on non-human reference.}
\vspace{-1em}
\label{tab:object_comparison}
\setlength{\tabcolsep}{4pt}
\footnotesize
\begin{tabular}{lccc}
\toprule
\textbf{Method}
& \textbf{ObjSim} $\uparrow$
& \textbf{SpkSim} $\uparrow$
& \textbf{Sync-C} $\uparrow$ \\
\midrule
LTX-Ingredients
& 0.6133
& 0.1960
& 3.6873 \\
DreamID-Omni
& 0.7091
& 0.4436
& 3.0302 \\

CineRef
& \textbf{0.7454}
& \textbf{0.5259}
& \textbf{5.0578} \\
\bottomrule
\end{tabular}
\end{table}

\begin{figure*}[t]
    \centering
    \includegraphics[width=1\linewidth]{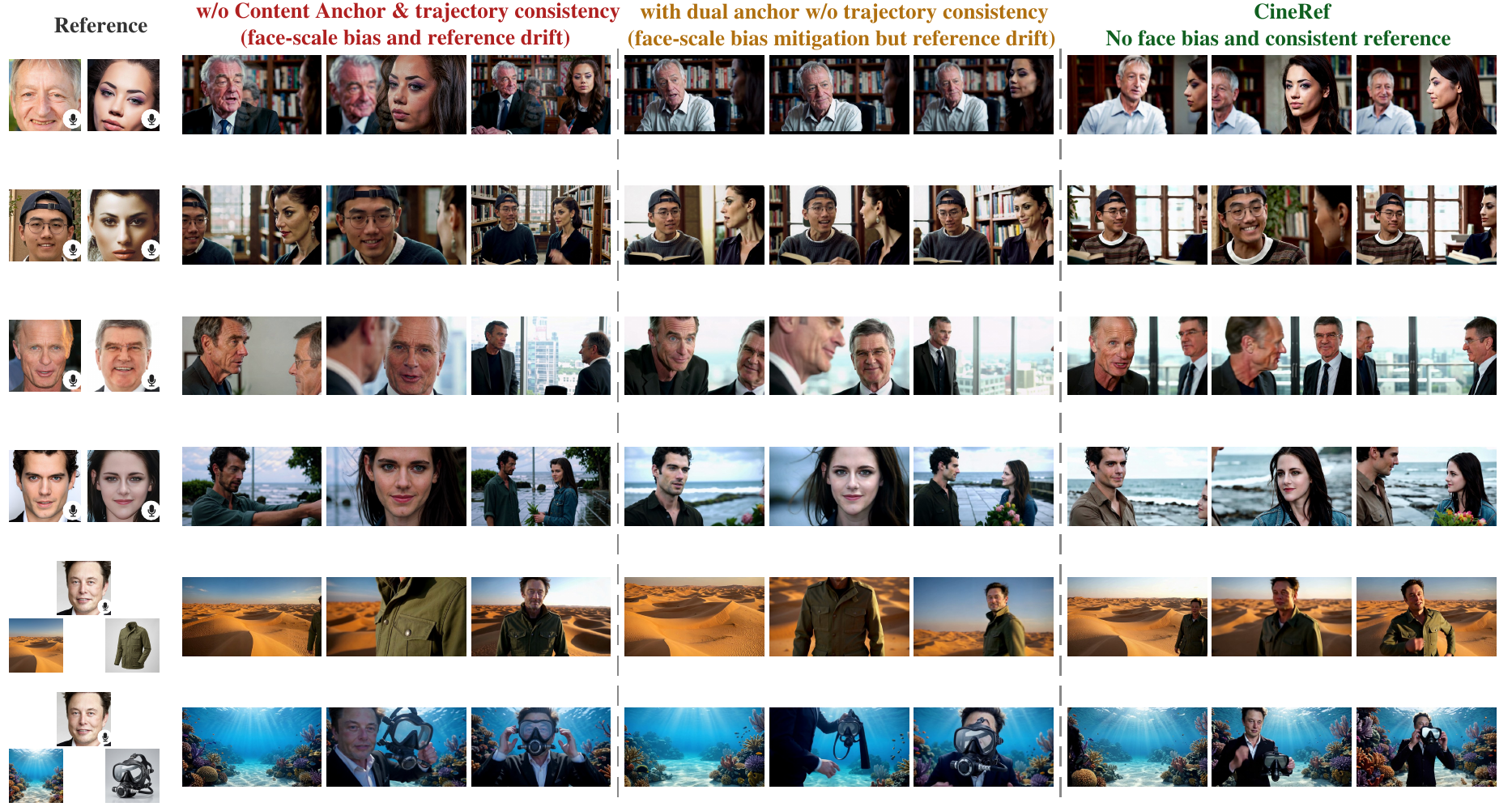}
    \vspace{-2em}
    \caption{Qualitative ablation of CineRef.
Training with the identity anchor alone introduces face-scale bias and reference drift. Dual-Anchor Reference Alignment effectively mitigates face-scale bias, but reference drift persists across shot transitions without trajectory consistency. The full CineRef achieves natural facial scales and consistent reference following across diverse cinematic variations, with improved generalization to hybrid reference settings.}
    \vspace{-1em}
    \label{fig:figure6}
\end{figure*}

\vspace{-1em}
\paragraph{Cinematic Reference-Guided Audio-Video Generation.}
We further evaluate CineRef on CineSet under diverse camera motions, shot transitions, and single- or multi-subject conditions. We compare against MiniMax-H3, DreamID-Omni \citep{guo2026dreamidomni}, and LTX-Ingredients, which support joint audio-video generation. As shown in Table~2, CineRef consistently achieves the highest FaceSim-Cur and FaceSim-Arc across all four settings. Notably, under the challenging multi-shot setting, CineRef achieves FaceSim-Cur scores of 0.7978 and 0.7225 on CineSet-single and CineSet-multi, respectively. CineRef also achieves the lowest LSE-D across all settings and outperforms LTX-Ingredients and DreamID-Omni in speaker similarity, although MiniMax-H3 remains stronger on SpkSim. These results show that CineRef preserves reference correspondence while maintaining audio-visual coherence under complex cinematic conditions. Failure cases are discussed in Appendix~\ref{failure_case}.
\vspace{-1em}
\paragraph{Non-human Reference Generalization.}
We further investigate whether the reference-following
capability learned through human identity supervision
generalizes to non-human subjects. Our explicit identity
supervision is derived solely from human face recognition
models, with no non-human identity annotations used
during training. At inference time, the reference set
is not restricted to human identities. As shown in
Fig.~\ref{fig:figure4}, each human character is specified
by a portrait and its reference audio, whereas an animal or an object is
provided as a visual appearance reference only.
CineRef must therefore establish non-human subject
correspondence from appearance alone while preserving
audio-conditioned human identities across camera motions,
shot transitions, and scene changes.

Qualitative results show that distinctive appearance
characteristics of non-human subjects are retained
despite the absence of explicit identity supervision
for these categories and subject-specific audio cues.
Quantitatively, unlike DreamID-Omni and LTX-Ingredients,
which leverage training data containing non-human
reference subjects, CineRef is trained on human-centric
reference-video pairs. Nevertheless, as shown in
Table~\ref{tab:object_comparison}, CineRef achieves the
highest ObjSim score of 0.7454, surpassing
DreamID-Omni and LTX-Ingredients by 5.1\% and 21.5\%
in relative terms (+0.0363 and +0.1321 absolute),
respectively, while also achieving superior speaker
similarity and lip synchronization confidence.
These results suggest that the learned
reference-to-generation correspondence is transferable
across subject categories and is not restricted to
human faces or audio-conditioned subjects, supporting
human identity supervision as an effective proxy for
more general reference-following capabilities.
We provide more visualizations in
Appendix~\ref{sec:additional_results}.
\begin{figure}
    \centering
    \includegraphics[width=1\linewidth]{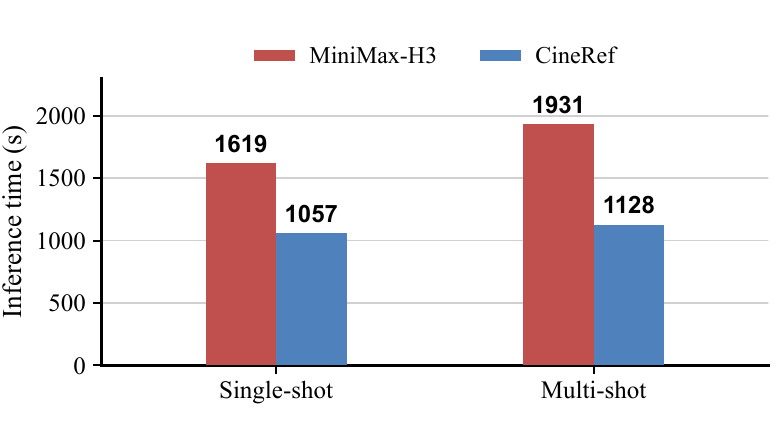}
    \vspace{-2em}
    \caption{Comparison of inference time.}
    \vspace{-2em}
    \label{fig:figure5}
\end{figure}
\paragraph{Inference Efficiency.}
As shown in Fig.~\ref{fig:figure5}, under the same hardware configuration, CineRef reduces the average inference time compared with MiniMax-H3 by approximately 35\% (1619s to 1057s) and 42\% (1931s to 1128s) in single- and multi-shot settings, respectively.
\begin{table}[t]
    \centering
            \footnotesize
    \begin{minipage}{1\linewidth}
        \centering
        \caption{Module ablation of CineRef on CineSet-multi.}
        \vspace{-1em}
        \label{tab:module_ablation}
        \setlength{\tabcolsep}{2.5pt}
        \resizebox{1\linewidth}{!}{
        \begin{tabular}{cccc|cc|cc}
        \toprule
        \multicolumn{4}{c|}{\textbf{Module}}
        & \multicolumn{2}{c|}{\textbf{Single-shot}}
        & \multicolumn{2}{c}{\textbf{Multi-shot}} \\
        \cmidrule(lr){1-4}
        \cmidrule(lr){5-6}
        \cmidrule(lr){7-8}

        \textbf{ID}
        & \textbf{Content}
        & \textbf{Traj}
        & \textbf{A/V}
        & \textbf{FaceSim-Cur $\uparrow$}
        & \textbf{SpkSim $\uparrow$}
        & \textbf{FaceSim-Cur $\uparrow$}
        & \textbf{SpkSim $\uparrow$} \\
        \midrule

        & & &
        & 0.1684 & 0.2547
        & 0.1708 & 0.2286 \\

        \cmark & & &
        & 0.6447 & 0.3018
        & 0.5718 & 0.2714 \\

        \cmark & \cmark & &
        & 0.6876 & 0.3295
        & 0.6143 & 0.2968 \\

        \cmark & \cmark & \cmark &
        & 0.7162 & 0.3417
        & 0.6897 & 0.3126 \\

        \cmark & \cmark & & \cmark
        & 0.6918 & 0.4219
        & 0.6197 & 0.3847 \\

        \cmark & & \cmark & \cmark
        & 0.7135 & 0.4298
        & 0.7046 & 0.3934 \\

        \cmark & \cmark & \cmark & \cmark
        & \textbf{0.7301}
        & \textbf{0.4466}
        & \textbf{0.7225}
        & \textbf{0.4106} \\

        \bottomrule
        \end{tabular}}
    \end{minipage}
\vspace{-2em}
\end{table}

\paragraph{Module Ablation.}
Table~\ref{tab:module_ablation} evaluates the contribution of each component in CineRef. The ID anchor provides the largest gain in identity preservation, improving FaceSim-Cur from 0.1684 to 0.6447 for single-shot generation and from 0.1708 to 0.5718 for multi-shot generation. However, as illustrated in Fig.~\ref{fig:figure6}, identity supervision alone can lead to enlarged faces and excessive appearance copying, limiting natural facial variations and cinematic composition. Incorporating the content anchor mitigates these artifacts while further improving FaceSim-Cur to 0.6876 and 0.6143, respectively. Reference Trajectory Consistency is particularly effective for multi-shot generation, increasing FaceSim-Cur from 0.6143 to 0.6897. Removing trajectory consistency leads to noticeable identity drift across shots, particularly under substantial changes in facial scale and viewpoint. Interestingly, the full CineRef also exhibits improved reference following for non-human elements, such as clothing, objects, and scenes, suggesting that the proposed supervision encourages learning more generalizable reference-to-generation correspondence. Audio-Visual Reference Binding provides the largest improvement in SpkSim, increasing it from 0.3417 to 0.4466 for single-shot generation and from 0.3126 to 0.4106 for multi-shot generation.

\begin{figure}[t]
    \centering
    \begin{minipage}{1\linewidth}
        \centering
        \subfloat[$\lambda_{\mathrm{id}}$]{
            \includegraphics[width=0.30\linewidth]
            {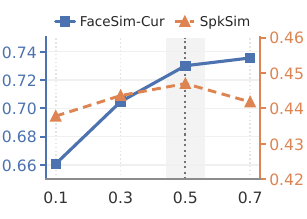}
            \label{fig:lambda_id}
        }
        \hfill
        \subfloat[$\lambda_{\mathrm{content}}$]{
            \includegraphics[width=0.30\linewidth]
            {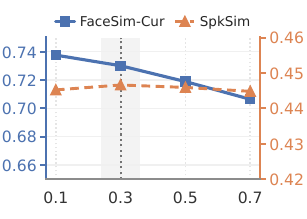}
            \label{fig:lambda_content}
        }
        \hfill
        \subfloat[$\lambda_{\mathrm{traj}}$]{
            \includegraphics[width=0.30\linewidth]
            {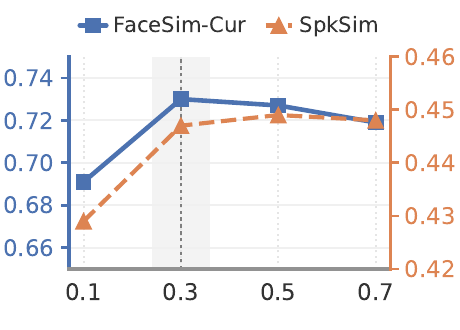}
            \label{fig:lambda_traj}
        }
        \vspace{-0.8em}
        \caption{Sensitivity analysis of the loss weights.}
        \label{fig:lambda_ablation}
        \vspace{-1em}
    \end{minipage}
\end{figure}

\paragraph{Hyperparameter Ablation.}
We study sensitivity to the three reference supervision weights in Fig.~\ref{fig:lambda_ablation}. Increasing $\lambda_{\mathrm{id}}$ consistently improves FaceSim-Cur, demonstrating the effectiveness of explicit identity supervision in strengthening reference correspondence. However, beyond 0.5, the improvement in FaceSim-Cur becomes marginal, while SpkSim starts to decrease, indicating that excessive identity supervision may compromise cross-modal reference following. For $\lambda_{\mathrm{content}}$, increasing its weight gradually reduces FaceSim-Cur, while SpkSim remains relatively stable. Considering the importance of mitigating excessive appearance copying and preserving natural facial content, we choose $\lambda_{\mathrm{content}}=0.3$ to balance reference fidelity and content preservation. For $\lambda_{\mathrm{traj}}$, increasing its weight from 0.1 to 0.3 substantially improves both FaceSim-Cur and SpkSim, suggesting that stronger trajectory consistency also benefits audio-visual reference correspondence. Further increasing the weight yields only marginal improvements, followed by slight performance degradation. Based on these observations, we adopt $\lambda_{\mathrm{id}}=0.5$, $\lambda_{\mathrm{content}}=0.3$, and $\lambda_{\mathrm{traj}}=0.3$ as our default configuration.

\section{Conclusion}
In this paper, we present \textbf{CineRef}, a unified framework for cinematic reference-guided audio-video generation that addresses fragile reference following under complex cinematic dynamics. Our key insight is that human identity serves as a reliable and measurable supervisory signal for learning generalizable reference-to-generation correspondence, rather than merely preserving human identities. By explicitly establishing and maintaining this correspondence during training, CineRef achieves robust reference following across large camera motions and frequent shot transitions while preserving natural content variations. More importantly, despite being trained exclusively on human-centric data, CineRef generalizes well to non-human references, highlighting the potential of human identity supervision for generalized reference following.

\section*{LLM Usage Statement}
OpenAI ChatGPT and Codex were used to assist with
manuscript drafting, language editing, and
debugging of experimental code. Their outputs
were reviewed and revised by the authors. The authors
verified the references and experimental results and
take full responsibility for the submission.
{
    \small
    \bibliographystyle{ieeenat_fullname}

}

\clearpage
\setcounter{page}{1}
\maketitlesupplementary

\section*{Contents}
\begin{itemize}
    \item \textbf{\ref{failure_case}. Failure Cases}
    \item \textbf{\ref{sec:Baseline and Evaluation Metrics}. Baseline and Evaluation Metrics}
    \item \textbf{\ref{sec: Dataset Construction}. Dataset Construction}
    \item \textbf{\ref{Sec: CineSet Benchmark Construction}. CineSet Benchmark Construction}
    \item \textbf{\ref{sec:additional_results}. Additional Qualitative Results}
\end{itemize}

\begin{figure*}[t]
    \centering
    \includegraphics[width=0.8\linewidth]{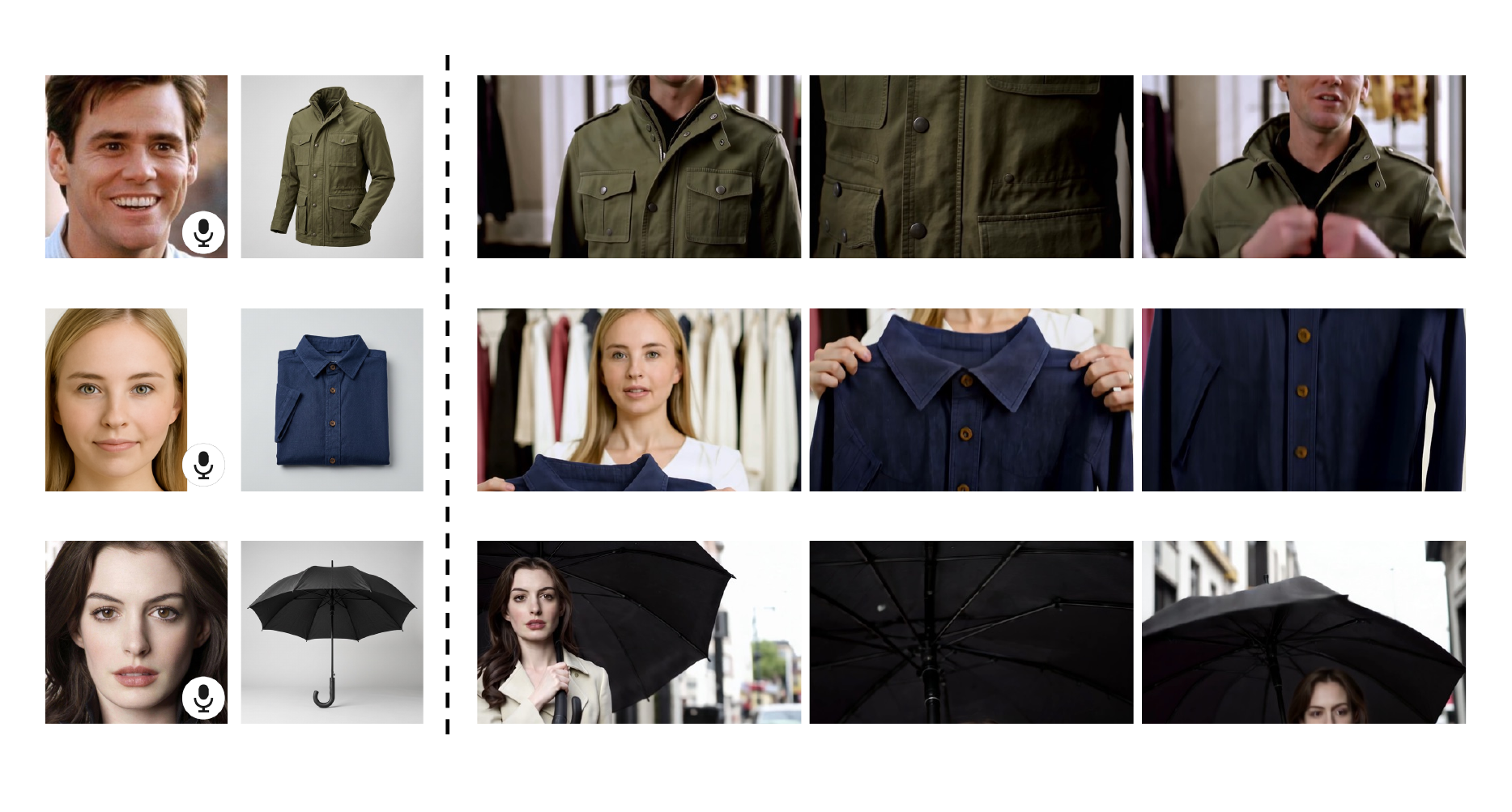}
    \caption{Failure cases of CineRef.
The model occasionally overemphasizes non-human references, resulting in object-centric compositions that partially or entirely exclude human subjects.}
    \label{fig:failure_cases}
\end{figure*}

\begin{table*}[h]
\centering
\caption{Evaluation metrics used on CineSet. \up\ and \down\
indicate that higher and lower values are better, respectively.
Sync-C and LSE-D are computed from the lip--audio distance curve
produced by SyncNet.}
\label{tab:metrics}
\setlength{\tabcolsep}{5pt}
\resizebox{\textwidth}{!}{
\begin{tabular}{llcl}
\toprule
\textbf{Category} & \textbf{Metric} & \textbf{Better} & \textbf{Description} \\
\midrule

Audio ID
& SpkSim
& \up
& Cosine similarity between speaker embeddings of generated and reference speech. \\

Visual ID
& FaceSim-Cur
& \up
& Face embedding similarity using CurricularFace (R101). \\

Visual ID
& FaceSim-Arc
& \up
& Face embedding similarity using ArcFace (InsightFace). \\

Object ID
& ObjSim
& \up
& Bidirectional DINOv2 patch similarity between generated and reference object regions. \\

Lip-sync
& Sync-C
& \up
& Lip--audio synchronization confidence. \\

Lip-sync
& LSE-D
& \down
& Lip--audio distance at the best temporal alignment. \\

Text following
& GmeScore
& \up
& Similarity between the video and the corresponding textual description using GME-Qwen2-VL-7B. \\

Visual
& Aesthetics
& \up
& Mean aesthetic score over sampled video frames. \\

\bottomrule
\end{tabular}
}
\end{table*}
\section{Failure Cases}
\label{failure_case}
Although CineRef demonstrates promising generalization to non-human references, limitations remain in balancing multiple references within complex cinematic compositions. As illustrated in Fig.~\ref{fig:failure_cases}, the model occasionally overemphasizes non-human references, resulting in excessive close-ups that partially or entirely exclude human subjects. This suggests that learning generalizable reference correspondence from human-centric supervision does not necessarily guarantee balanced reference following. Future work could explore composition-aware supervision to improve the joint preservation of heterogeneous references.

\section{Baseline and Evaluation Metrics}
\label{sec:Baseline and Evaluation Metrics}
\paragraph{Baseline settings.}
For \textbf{DreamID-Omni}, we use the default setting of 50 denoising steps with classifier-free guidance (CFG). Since DreamID-Omni does not natively support multi-shot inference, we generate each shot independently using its corresponding shot-level description. Global video attributes are kept consistent across shots, while shot-specific descriptions control the content and dynamics of individual shots. Since \textbf{MiniMax-H3} natively supports multi-shot generation, we use the default inference hyperparameters with 50 denoising steps and CFG.

\paragraph{CineSet evaluation.}
For CineSet, we evaluate reference-guided audio-video
generation from five complementary aspects: speaker
identity, visual reference fidelity, lip synchronization,
semantic consistency, and visual quality.
\textbf{SpkSim} measures the cosine similarity between
speaker embeddings of the generated and reference speech,
focusing on whether the generated voice preserves the
reference timbre rather than the spoken content.
For visual reference fidelity, we report both
\textbf{FaceSim-Cur} and \textbf{FaceSim-Arc}, computed
using CurricularFace and ArcFace, respectively.
Using two independent face recognition models provides
complementary measurements of facial ID preservation
and reduces dependence on a single embedding space.
For non-human objects, \textbf{ObjSim} measures
fine-grained appearance preservation through
bidirectional matching of foreground DINOv2 patch
features between the generated and reference objects.
For audio-visual synchronization, \textbf{Sync-C}
measures the confidence of the best lip--audio alignment,
while \textbf{LSE-D} measures the corresponding alignment
distance. The two metrics are complementary: higher
Sync-C indicates a more distinctive synchronization
match, whereas lower LSE-D indicates a smaller
lip--audio discrepancy. Beyond reference fidelity,
\textbf{GmeScore} evaluates semantic consistency between
the generated video and the corresponding textual
description, capturing whether the generated content
follows the intended scene and actions. Finally,
\textbf{Aesthetics} measures the perceptual aesthetics
of generated frames. Higher values indicate better performance for all metrics except LSE-D.

\paragraph{OpenS2V evaluation.}
Following the OpenS2V benchmark, we report seven component metrics together with the overall \textbf{TotalScore}. \textbf{Aesthetics} measures the perceptual and visual quality of the generated video, while \textbf{MotionSmoothness} evaluates temporal smoothness and motion continuity. \textbf{MotionAmplitude} measures the magnitude of motion in the generated content, reflecting whether the model can produce sufficiently dynamic videos rather than nearly static outputs. \textbf{FaceSim} evaluates facial ID similarity between the generated subject and the reference image. \textbf{GmeScore} measures the semantic relevance between the generated video and the input condition, while \textbf{NexusScore} evaluates subject consistency across the generated video. \textbf{NaturalScore} measures the naturalness of the generated subject and penalizes artifacts such as unnatural appearance or copy-and-paste behavior. \textbf{TotalScore} summarizes the overall generation performance across these complementary aspects. Higher values indicate better performance for all OpenS2V metrics. 

\paragraph{ObjSim.}
Given a reference object region $R$ and its corresponding
generated object region $\hat{R}_s$ at frame $s$, we
extract L2-normalized foreground patch features using
a pretrained DINOv2 encoder, denoted by
$\{r_i\}_{i=1}^{N}$ and $\{g_j^s\}_{j=1}^{M_s}$,
respectively. The frame-level similarity is defined as
\begin{equation}
\begin{aligned}
\mathcal{S}_{\mathrm{obj}}(R,\hat{R}_s)
=\frac{1}{2}\Bigg(
&\frac{1}{N}\sum_{i=1}^{N}
\max_j r_i^\top g_j^s\\
+&\frac{1}{M_s}\sum_{j=1}^{M_s}
\max_i r_i^\top g_j^s
\Bigg),
\end{aligned}
\end{equation}
where $N$ and $M_s$ denote the numbers of foreground
patches in the reference and generated object regions,
respectively. The bidirectional formulation captures
both reference appearance retention and generated
appearance fidelity without requiring explicit spatial
alignment. We obtain the video-level score by averaging
over valid object observations:
\begin{equation}
\text{ObjSim}
=\frac{1}{|\mathcal{V}|}
\sum_{s\in\mathcal{V}}
\mathcal{S}_{\mathrm{obj}}(R,\hat{R}_s),
\end{equation}
where $\mathcal{V}$ denotes the set of valid frame
indices containing the target object.

\section{Dataset Construction}
\label{sec: Dataset Construction}
\subsection{Reference Image Construction}
Reference image construction plays an important role in reference-guided video generation. A straightforward approach is to segment the foreground subject from the original video frames and directly use it as the reference image for the corresponding clip. However, references extracted from the same clip can be overly similar to the target frames, encouraging the model to exploit a copy-and-paste shortcut rather than learning robust reference-to-generation correspondence. To alleviate this issue, we construct reference images through a hierarchical retrieval process that considers both character identity and appearance consistency across long-form videos.

Given a long-form video, we first perform face-based identity tracking and aggregate ArcFace embeddings within each trace to obtain a trace-level identity representation. We then cluster temporally separated traces belonging to the same character based on these representations. For each trace, we sample several frames and extract the foreground subject using a segmentation model. Qwen-VL then evaluates the sampled frames based on clarity, body completeness, face completeness, and lighting quality, and selects the highest-scoring frame as the trace representative.

Identity consistency alone is insufficient for reference retrieval, since the same character may appear with different clothing, makeup, hairstyles, or other visual styling throughout the video. A reference with a mismatched appearance configuration can weaken appearance following during generation. We therefore further partition each identity cluster according to appearance consistency. Specifically, representative frames are first grouped using DINOv2 features to obtain coarse appearance clusters, reducing the search space for subsequent comparison. Qwen-VL then performs fine-grained appearance verification within each group, merging traces with consistent character styling while separating those with different appearance configurations. Through this hierarchical identity-and-appearance association, we retrieve high-quality reference images from temporally distant traces that match both the character ID and target appearance. This reduces direct appearance overlap between the reference and target clip while preserving consistent character styling, discouraging copy-and-paste shortcuts and improving reference following.

\subsection{Scene Image Construction}
In addition to reference images, scene images provide important spatial context for audio-video generation. However, directly extracting scene images from source videos is non-trivial, as most frames contain foreground subjects and cannot serve as clean scene references. We therefore adopt a three-stage strategy consisting of \textbf{candidate sampling}, \textbf{scene ranking}, and \textbf{foreground removal}. To reduce the computational cost of processing all frames, we first uniformly sample 16 frames from each video clip as candidates. We then evaluate each candidate based on foreground occupancy and scene complexity using Qwen-VL (Qwen3.5-397B), and select the frame with the highest score. Finally, SAM3 segments the foreground person and generates its mask, after which Qwen-Image-ControlNet-Inpainting removes the foreground region and reconstructs the missing background. The resulting image is used as the scene reference.

\begin{figure*}[h]
    \centering
    \includegraphics[width=1\linewidth]{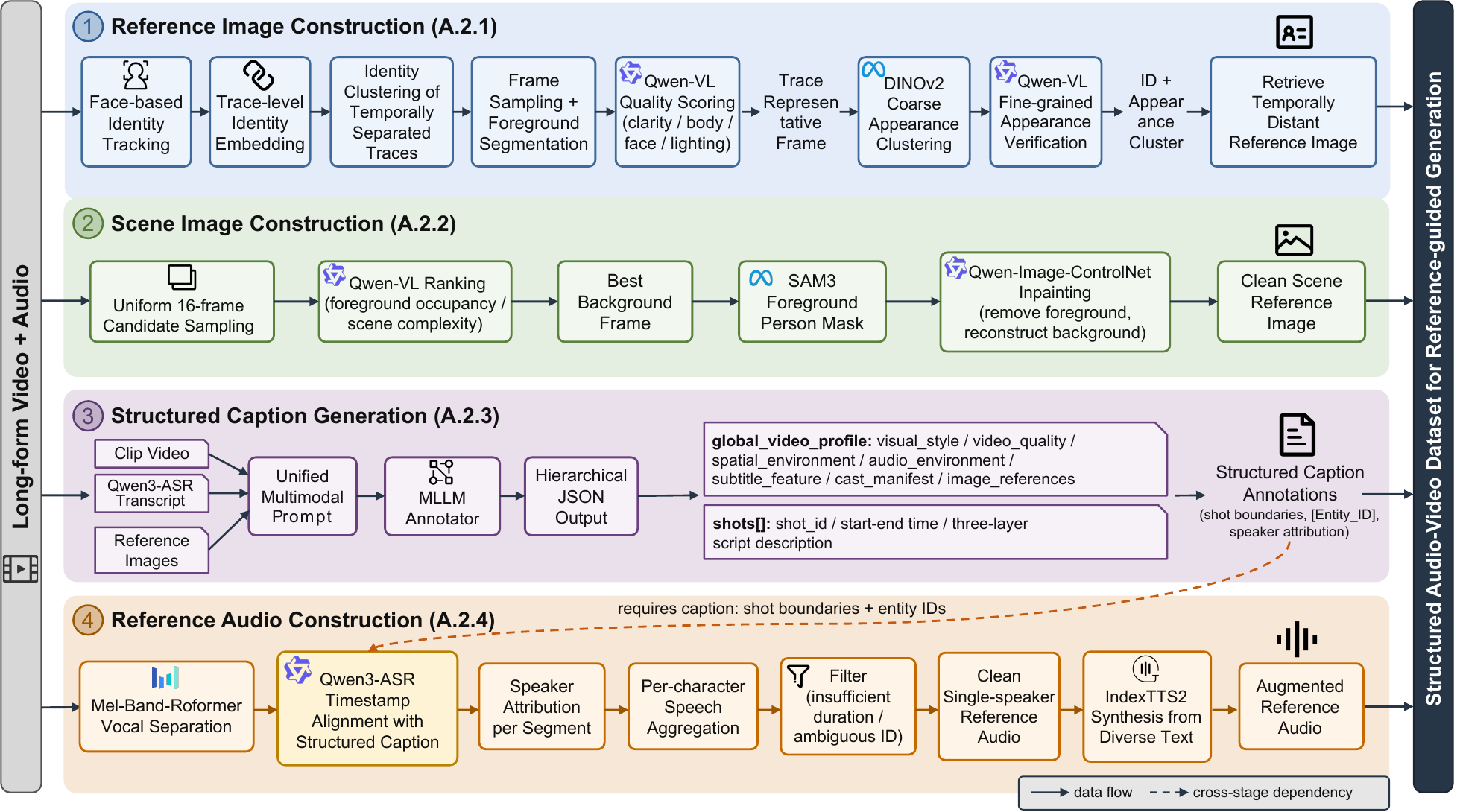}
    \caption{Overview of the training data construction pipeline: reference image construction, scene image construction, structured caption generation, and reference audio construction.}
    \label{fig:dataset_pipeline}
\end{figure*}

\subsection{Reference Audio Construction}

Reference audio should provide clean and reliable timbre information for each character. We construct it in two stages: \textbf{character speech extraction} and \textbf{speech augmentation}. First, we separate vocals from the original audio using Mel-Band-Roformer. We then align the Qwen3-ASR timestamps with the structured caption annotations described below. This alignment identifies the speaking character for each speech segment. Speech segments belonging to the same character are subsequently aggregated. Characters with insufficient speech duration or ambiguous identity correspondence are filtered out. This yields clean single-speaker reference audio.

The extracted speech may still have limited linguistic diversity. We therefore use it as a timbre prompt for IndexTTS2 to synthesize additional speech from diverse text. This improves linguistic diversity and phoneme coverage while preserving the character's timbre. The resulting audio provides richer and more robust references for generation.

\subsection{Structured Caption Generation}
Conventional video captions often compress an entire clip into a single coarse description. This makes shot-level changes difficult to model and obscures the distinction between persistent attributes and transient dynamics. We therefore introduce \textbf{Structured Caption Generation}, where an MLLM is used to convert each video clip into a hierarchical structured annotation.

Each sample contains two levels. The first is a \textbf{global profile} shared across all shots. It records persistent information such as visual style, scene environment, audio environment, subtitle attributes, and the static appearance of each character. It also stores the correspondence between reference images and their associated entities or scenes. The second level is a \textbf{shot list} obtained from shot-boundary segmentation. Each shot contains its temporal boundary together with a description of camera configuration, lighting, character actions, dialogue, and other local dynamics. This decomposition explicitly separates cross-shot invariants from shot-level variables.

To provide more explicit supervision for cross-shot consistency and audio-visual correspondence, we further structure the annotation from four complementary aspects.

\emph{(i) Static--dynamic decoupling via entity anchoring.}
Each core entity is assigned a persistent composite tag, such as
\texttt{[middle-aged-man\_A]}, which is reused across all shots.
The tag contains only clip-persistent attributes, while actions, emotions,
and temporary props are described separately at the shot level.
We record fine-grained static appearance once in the global cast manifest.
This decouples character identity from transient dynamics and strengthens
cross-shot subject consistency.

\emph{(ii) Global-to-local context injection.}
The global profile provides shared visual, spatial, and audio context for all
shot-level descriptions.
These attributes include visual style, lighting characteristics, scene
environment, ambient sound, and acoustic properties.
Conditioning each shot on this shared context encourages consistent rendering
across shot transitions.

\emph{(iii) Explicit cinematic and action supervision.}
Each shot is annotated with its camera configuration, lighting condition,
and character actions.
We further describe the temporal relation between character actions and speech
when applicable.
This provides fine-grained supervision for cinematic dynamics and
audio-conditioned motion.

\emph{(iv) Hard audio-visual temporal alignment.}
Speech is explicitly associated with its corresponding entity and delimited by
fixed boundary tokens,
\texttt{[entity\_ID:voice-state]\textless S\textgreater ... \textless E\textgreater}.
The voice state distinguishes on-screen speech, voice-over, and inner monologue
according to their visual correspondence.
Synchronized non-verbal sounds and foley events are also explicitly annotated.
This provides direct supervision for speaker attribution, lip synchronization,
and audio-visual correspondence.

Overall, the structured caption represents each video as a combination of
persistent global attributes, shot-level dynamics, and temporally aligned
audio-visual events. This provides more precise and decomposed supervision for
cinematic audio-video generation.

\begin{table*}[t]
\centering
\caption{Distribution of camera motion patterns in the multi-shot and single-shot CineSet scripts. \textbf{The multi-shot variant is counted by shot}: the single-subject subset contains 180 shots from 60 samples, while the multi-subject subset contains 120 shots from 40 samples. The single-shot variant is counted by sample (60 single-subject and 40 multi-subject samples). Since a single shot may contain multiple motion patterns, the row counts can sum to more than the total number of shots; the single-subject subset contains an average of 1.36 motion types per shot. Neither variant contains samples that remain fully static throughout the entire video.}
\label{tab:motion-dist}
\begin{tabular}{ccccc}
\toprule
 & \multicolumn{2}{c}{\textbf{Multi-shot (by shot)}}
 & \multicolumn{2}{c}{\textbf{Single-shot (by sample)}} \\
\cmidrule(lr){2-3}\cmidrule(lr){4-5}
\textbf{Motion Pattern}
& Single ($n{=}180$)
& Multi ($n{=}120$)
& Single ($n{=}60$)
& Multi ($n{=}40$) \\
\midrule
Push-in / Pull-out / Zoom & 93 & 62 & 24 & 20 \\
Lateral / Tracking Motion & 51 & 52 & 11 & 12 \\
Handheld Motion           & 46 & 24 & 25 & 12 \\
Pan                       & 41 & 21 &  4 &  6 \\
Orbit / Rotation          &  7 &  6 & 21 & 14 \\
Crane / Elevation         &  6 &  3 &  7 &  6 \\
Static Camera             &  1 &  1 & -- & -- \\
\bottomrule
\end{tabular}
\end{table*}

\section{CineSet Benchmark Construction}
\label{Sec: CineSet Benchmark Construction}

We construct \textbf{CineSet}, a benchmark for reference-guided multi-subject video generation conditioned on character reference images, reference speech, and structured storyboards. Each sample contains reference images for one or more characters, the corresponding reference audios, and a storyboard specifying both global video attributes and shot-level dynamics. CineSet contains 100 samples, including 60 single-subject samples and 40 multi-subject samples. Each multi-subject sample contains two characters appearing across different shots, providing a challenging setting for evaluating cross-shot ID preservation. In total, CineSet includes 140 reference images and 140 reference audios.

To disentangle the effects of camera motion and shot transitions, we construct \textbf{multi-shot} and \textbf{single-shot} variants for the same set of samples. The multi-shot variant consists of three 5-second shots separated by hard cuts, resulting in a total duration of 15 seconds. The single-shot variant removes all hard cuts and merges the original actions and dialogue into one continuous 10-second shot. Both variants are designed with diverse camera motions, and no sample remains fully static throughout the video. The statistics are presented in Table~\ref{tab:motion-dist}. In the multi-shot variant, 298 of 300 shots explicitly contain camera motion. Push-in, pull-out, and zoom are the most frequent patterns, followed by lateral/tracking and handheld motions. Since a single shot may involve multiple motion patterns, these categories are not mutually exclusive. For the single-shot variant, we construct a pool of 30 camera-motion trajectories, including 20 general trajectories and 10 single-subject-specific trajectories, and distribute them across the benchmark to ensure diverse and balanced motion coverage. All videos are generated at $1344\times768$ resolution and 24~FPS. This controlled design enables systematic evaluation of ID consistency, speaker similarity, and audio-visual synchronization under diverse camera motions and shot-transition patterns.

\section{Additional Qualitative Results}
\label{sec:additional_results}
\vspace{-2cm}
\begin{figure*}[b]
    \centering
    \includegraphics[width=1\linewidth]{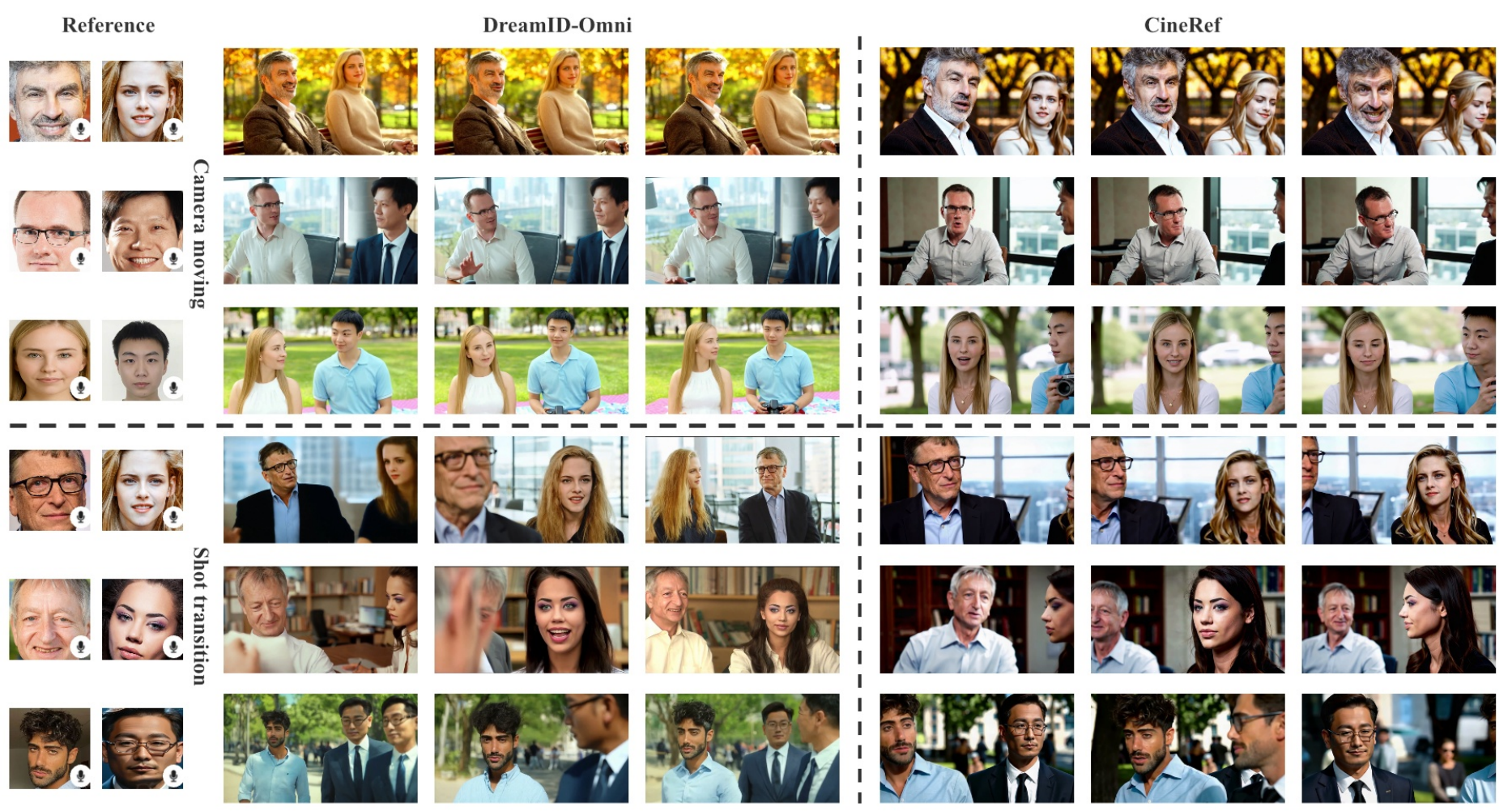}
    \caption{Additional visualization. }
    \label{fig:additional_vis_1}
\end{figure*}

\begin{figure*}[h]
    \centering
    \includegraphics[width=1\linewidth]{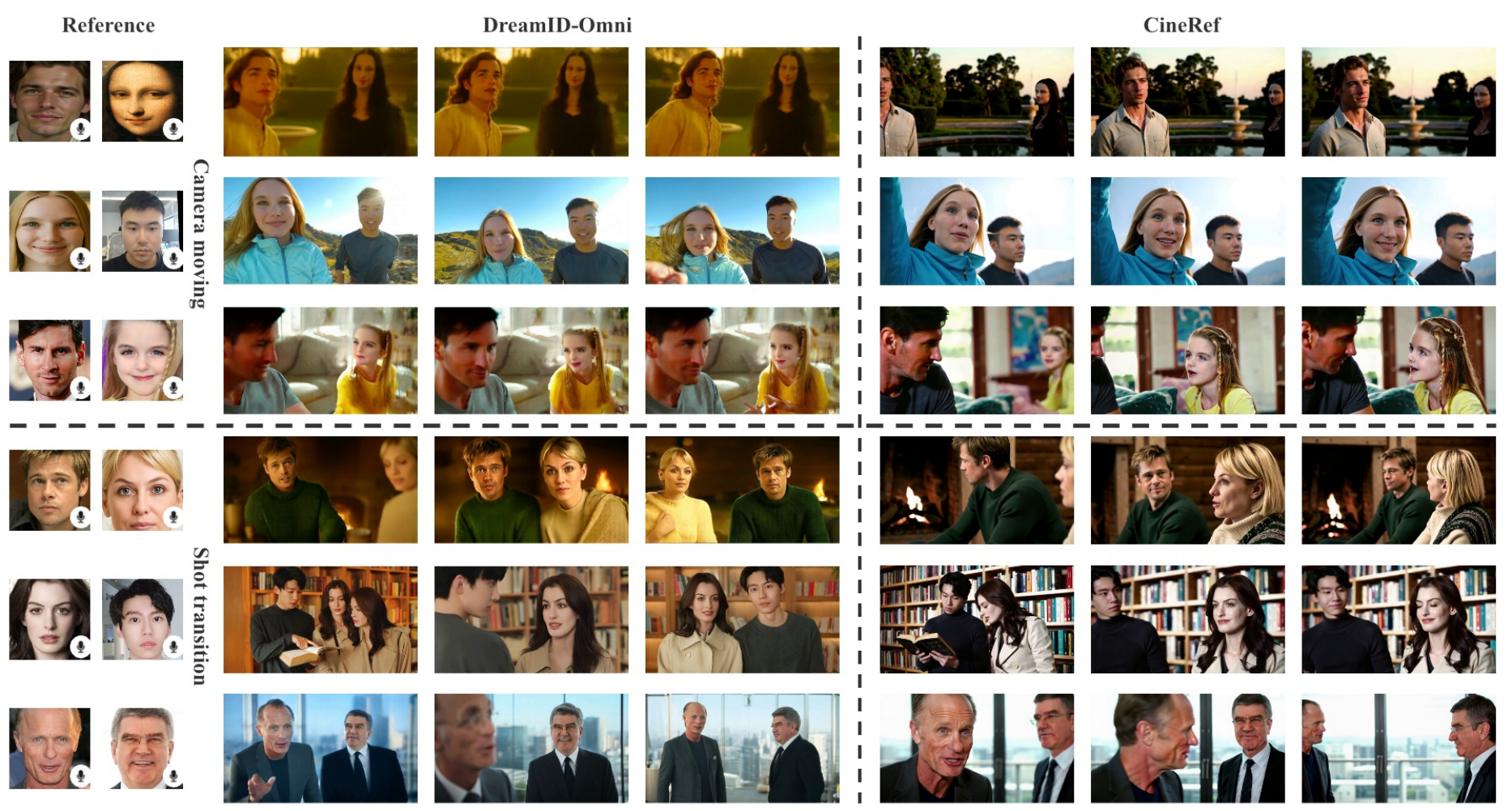}
    \caption{Additional visualization. }
    \label{fig:additional_vis_2}
\end{figure*}

\begin{figure*}[h]
    \centering
    \includegraphics[width=1\linewidth]{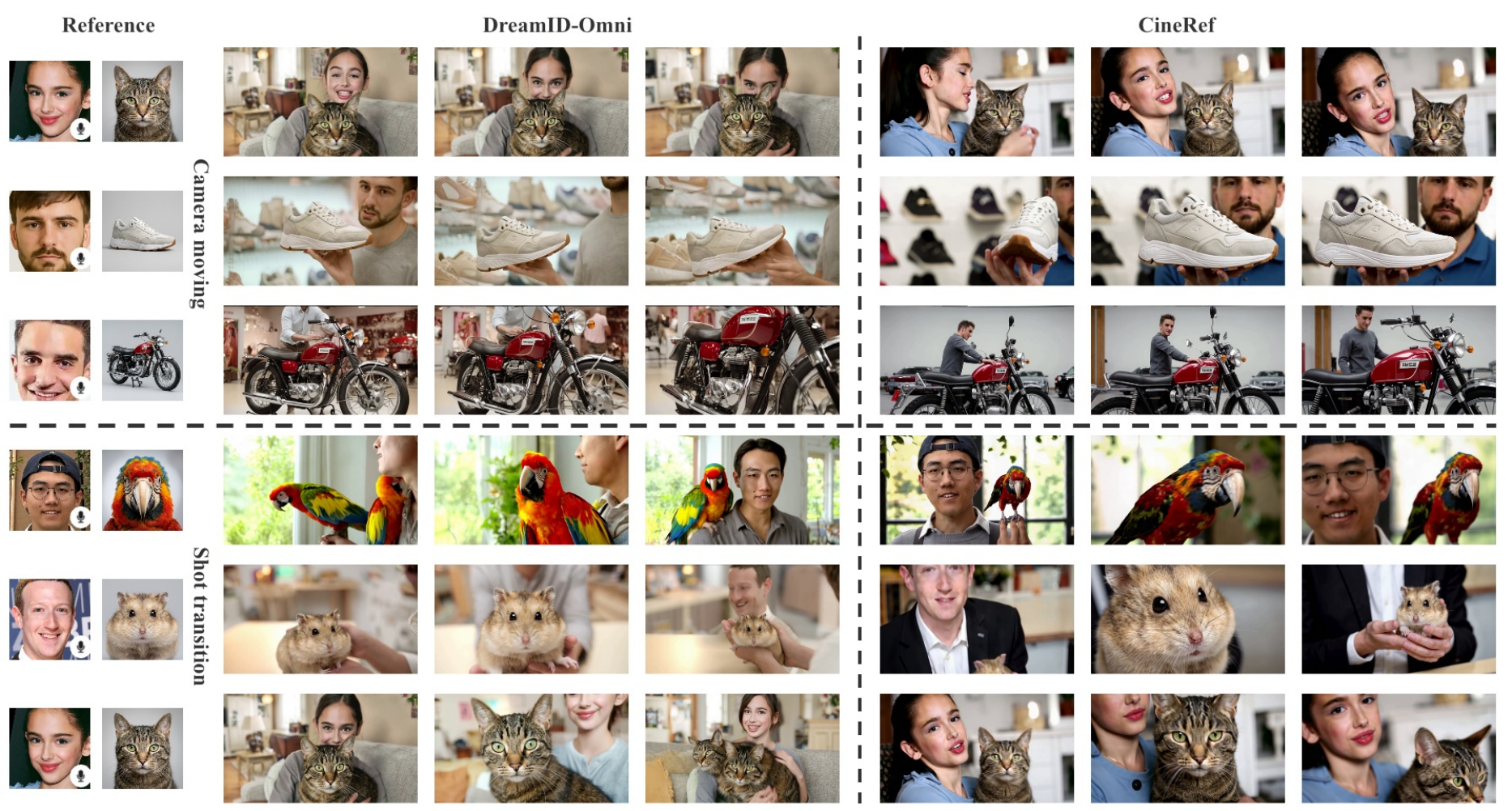}
    \caption{Additional visualization. }
    \label{fig:additional_vis_3}
\end{figure*}

\begin{figure*}[h]
    \centering
    \includegraphics[width=1\linewidth]{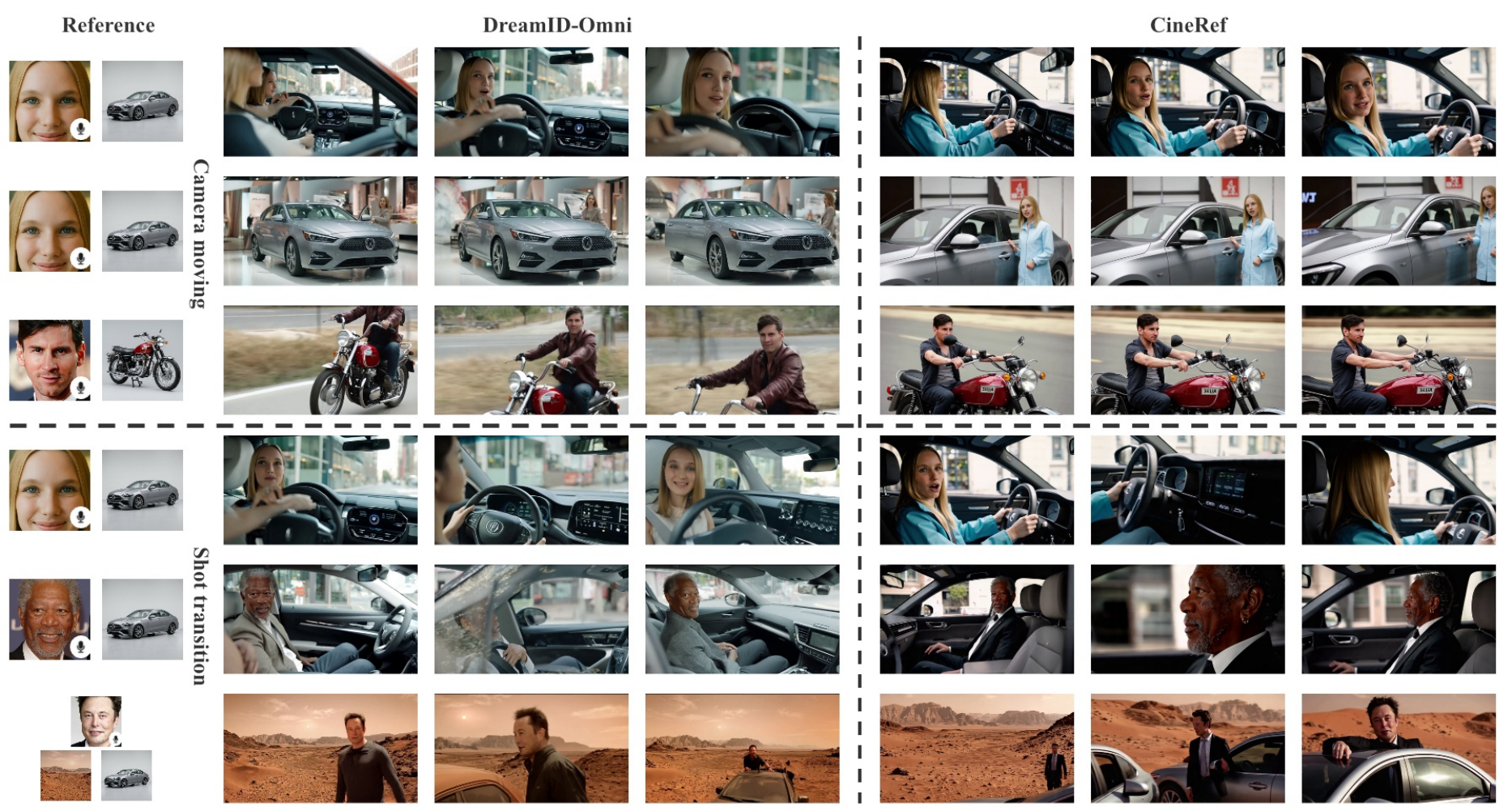}
    \caption{Additional visualization. }
    \label{fig:additional_vis_4}
\end{figure*}

\begin{figure*}[h]
    \centering
    \includegraphics[width=1\linewidth]{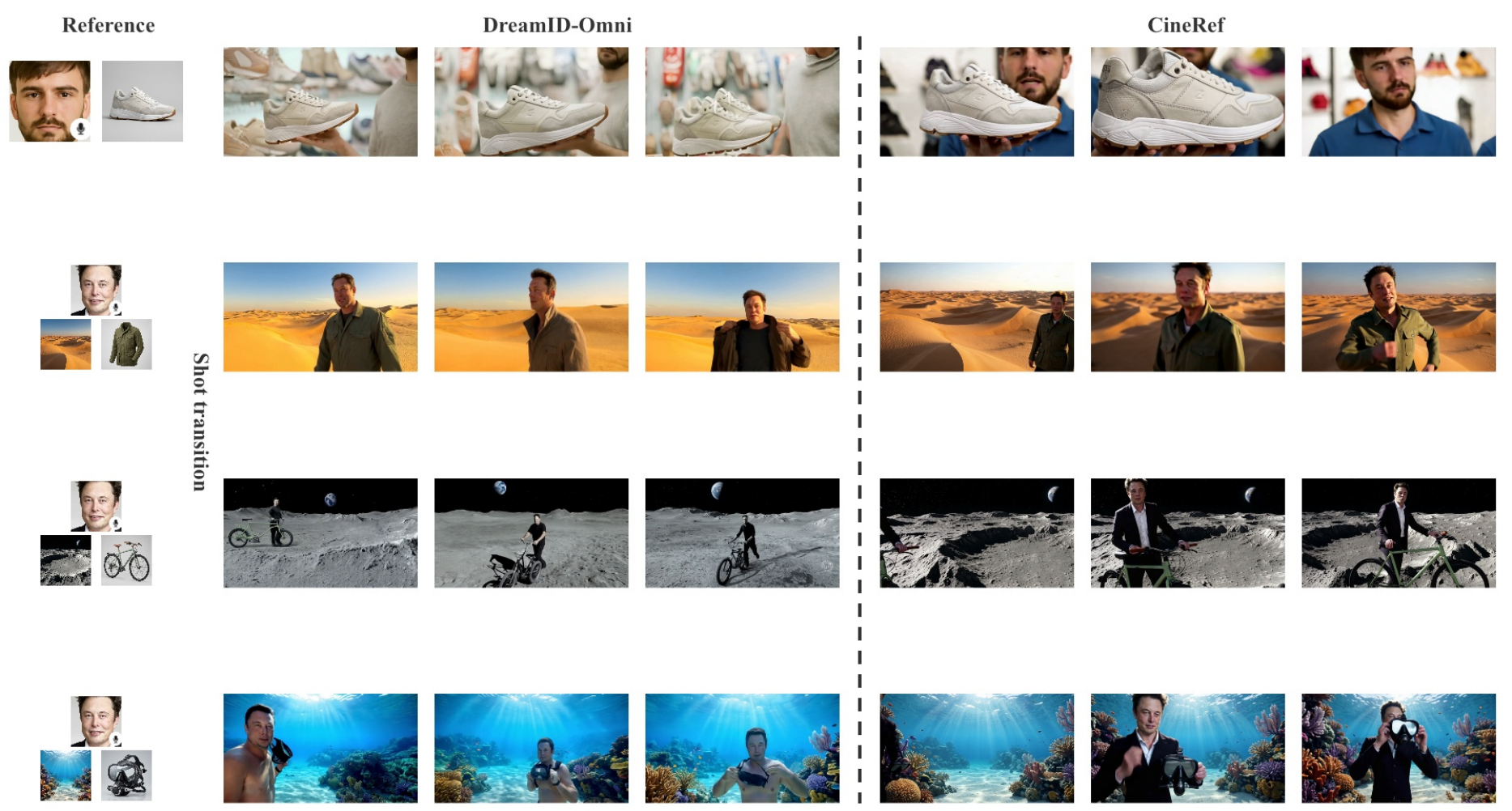}
    \caption{Additional visualization. }
    \label{fig:additional_vis_5}
\end{figure*}

\end{document}